\documentclass{article} 
\usepackage{iclr2027_conference,times}

\usepackage{amsmath,amsfonts,bm}

\def\eqref#1{equation~\ref{#1}}

\def\1{\bm{1}}

\DeclareMathAlphabet{\mathsfit}{\encodingdefault}{\sfdefault}{m}{sl}
\SetMathAlphabet{\mathsfit}{bold}{\encodingdefault}{\sfdefault}{bx}{n}

\usepackage[hypertexnames=false]{hyperref}
\usepackage{url}

\usepackage{booktabs}
\usepackage{multirow}
\usepackage{tabularx}
\usepackage{algorithm}
\usepackage{algpseudocode}
\usepackage[table]{xcolor}
\usepackage{amsmath}
\usepackage{amssymb}
\usepackage{graphicx}
\usepackage{wrapfig}
\usepackage{capt-of}
\usepackage{placeins}

\title{RACE: Refresh-Anchored Cache\\for Diffusion Acceleration}

\author{%
Yu He\textsuperscript{1}\thanks{Equal contribution.}\hspace{0.4em}, Haoyang Tong\textsuperscript{1,2,4}\footnotemark[1]\hspace{0.4em}, Fang Li\textsuperscript{1},
Lichen Ma\textsuperscript{1,3}, Luohang Liu\textsuperscript{1}, Jingling Fu\textsuperscript{1},\\
\bfseries  Zhen Chen\textsuperscript{1}, Jinbao Xue,
Ke Zhang\textsuperscript{1}, Junshi Huang\textsuperscript{1}\thanks{Corresponding author.} \\
\textsuperscript{1}JD.com \quad \textsuperscript{2}MAIS \& NLPR, CASIA \quad \textsuperscript{3}Xi'an Jiaotong University\quad \textsuperscript{4}ZGCA\\
\texttt{\{heyu2579, junshi.huang\}@gmail.com} \\
\texttt{tonghaoyang22@mails.ucas.ac.cn}
}

\newcolumntype{Y}{>{\centering\arraybackslash}X}
\newcolumntype{C}[1]{>{\centering\arraybackslash}p{#1}}

\iclrfinalcopy 
\begin{document}

\maketitle
\pagestyle{plain} 

\begin{abstract}

    Flow matching methods have made advanced progress in image and video generation, yet their iterative sampling remains computationally expensive.
    Cache-based acceleration explores computational redundancy and approximates velocity in certain skipped steps.
    However, velocity approximation errors accumulate through sampler updates, resulting in the perturbed state for velocity prediction in cache refresh.
    To improve velocity prediction in cache refresh, the state displacement in the preceding updates should be adjusted.
    Moreover, we propose that the distribution of state and velocity updates is related along local generation trajectory.
    This distribution constraint can be easily applied on the estimation of velocity at reuse steps.
    Building on these insights, we propose \textbf{RACE} (Refresh-Anchored Cache), a training-free framework that combines state-guided velocity extrapolation with refresh-anchored integral correction.
    RACE uses the evolving state to guide velocity prediction and refresh-endpoint errors to compensate for state deviations accumulated during reuse steps. 
    Each refresh step thus serves as an anchor both for subsequent velocity approximation and preceding state correction. 
    RACE is compatible with existing cache schedulers and requires no additional network computation or hyper-parameters tuning. 
    Extensive experiments on FLUX.1-dev, Wan 2.1, HunyuanVideo, and MiniMax-H3 demonstrate that RACE achieves state-of-the-art latency-fidelity trade-offs.
    Code is available at \textcolor{blue}{\url{https://github.com/ysng123/RACE}}.

\end{abstract}
\section{Introduction}
\label{sec:introduction}

Diffusion~\citep{ho2020ddpm,song2021ddim} and flow matching models~\citep{lipman2023flowmatching,tong2026egfm} have advanced high-quality image generation~\citep{rombach2022latentdiffusion,wu2025qwenimage,esser2024sd3} and video generation~\citep{yang2025cogvideox,kong2024hunyuanvideo,blattmann2023svd}. Iterative network computations during multi-step sampling, however, remain a major inference bottleneck~\citep{lu2022dpmsolver}. 
Cache-based acceleration explores computational redundancy across adjacent sampling steps, replacing certain network computations with information from previous steps to reduce inference cost~\citep{ma2024deepcache,zhao2025pab,lv2025fastercache}.

Existing works~\citep{zou2025toca,kahatapitiya2025adacache} mainly address two foundational questions: when to refresh the cache, and how to use cached information to approximate the current output~\citep{bu2026dicache}. 
Cache scheduling allocates computation by identifying redundancy across steps. 
TeaCache~\citep{liu2025teacache} estimates accumulated error from the discrepancy of inputs modulated by timestep embedding.
SeaCache~\citep{chung2026seacache} improves the feature-distance measurement through spectral alignment, adapting refresh decisions to the dynamics of generation. 
Methods of cache reuse focus on improving approximation accuracy at reuse steps.
TaylorSeer~\citep{liu2025taylorseer} improves feature prediction based on the temporal evolution of historical features, and DiCache~\citep{bu2026dicache} uses online observations from shallow layers to align historical caches with the current feature trajectory. 
Together, adaptive cache schedules and more accurate cache utilization improve speed–quality performance.

However, it should be noted that when network computations are skipped, the intermediate state remains evolving~\citep{chu2025omnicache}. 
In the generation process driven by the velocity field, errors in the estimated velocity propagate through sampler updates to subsequent states and affect full network computation at later refresh steps~\citep{peng2026ertacache,haghighi2026sencache}. 
Specifically, a refresh step predicts the ``precise'' velocity with current state, while the input state is already contaminated by the displacement of estimated velocity at preceding reuse steps. 
Mitigating the impact of accumulated velocity errors becomes a key task while rarely mentioned for caching acceleration. 
This motivates us to improve the accuracy of velocity estimation in future reuse steps and simultaneously correct the accumulated historical errors.

Our main idea is that \textbf{refresh steps characterize local distributions that can be used to model the state-velocity relations and velocity displacement}. 
We observe that the updates of latent state and velocity exhibit a linear relation over a local interval of the generation trajectory. 
Using the state and velocity of refresh steps as endpoints, the velocity at subsequent reuse steps is extrapolated under the constraint of linear relation.
Similarly, the velocity displacement at reuse steps can be linearly interpolated within two endpoints of refresh steps. 
The displacement of velocity within two refresh steps is compensated to the state after the refresh step, mitigating the impact of estimation errors. 

\begin{figure}[t]
    \centering
    \includegraphics[width=\linewidth]{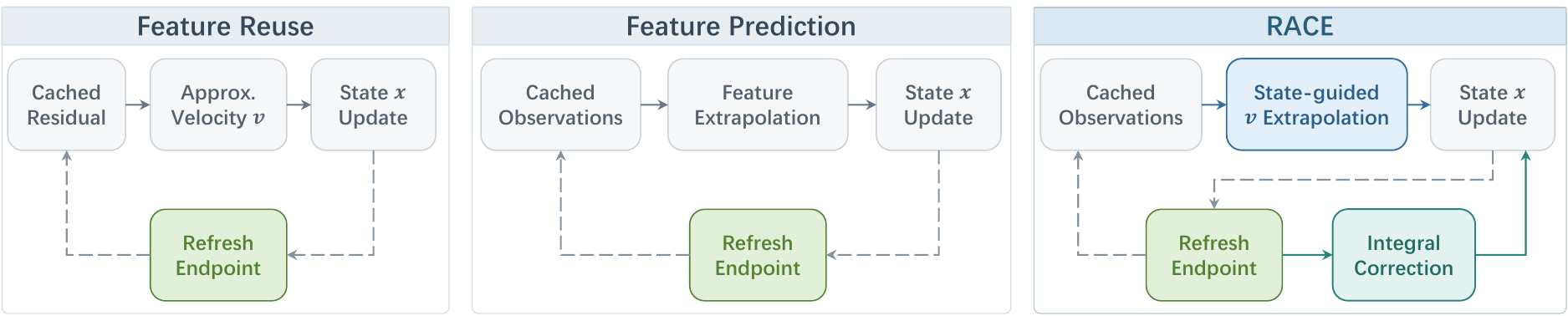}
    \vspace{-12pt}
    \caption{Comparison of cache utilization mechanisms. Feature reuse approximates outputs from cached residual, while feature prediction extrapolates features from cached observations. RACE uses the current state to guide velocity extrapolation and refresh endpoints to correct state deviations.}
    \label{fig:intro}
    \vspace{-12pt}
\end{figure}

Motivated by the above insights, we propose \textbf{Refresh-Anchored Cache (RACE)}, which combines state-guided velocity extrapolation with state correction. 
As shown in Fig.~\ref{fig:intro}, RACE uses previous refresh endpoints and the current state to guide velocity extrapolation, and corrects the state after each refresh step using the integrated velocity error over the reuse interval that has just gone through.

Our main contributions are as follows: 
(1) We analyze the linear relation of state-velocity updates and emphasize the importance of state information for velocity estimation. Multiple steps' information are involved in the relation regression and thus improve the velocity estimation. 
(2) We study the impact of accumulated displacements in historical velocity estimation, and propose a correction strategy to adjust the displacement in state update. This correction strategy complements the linear relation modeling, leading to our Refresh-Anchored Cache (RACE) without additional network computation or hyper-parameters tuning. 
(3) RACE achieves state-of-the-art performance on FLUX~\citep{blackforestlabs2024flux}, Wan~\citep{wan2025wan}, HunyuanVideo~\citep{kong2024hunyuanvideo}, and MiniMax-H3~\citep{minimax2026h3}, demonstrating its effectiveness for image and video generation.

\section{Related Work}

\paragraph{Diffusion Model Inference Acceleration.}
Diffusion inference acceleration mainly includes sampling-step reduction~\citep{zhao2023unipc}, low-precision computation~\citep{shang2023ptq4dm}, and cross-step computation reuse~\citep{selvaraju2024fora}. 
For sampling-step reduction, efficient solvers such as DPM-Solver~\citep{lu2022dpmsolver, lu2025dpm} reduce neural function evaluations through improved numerical integration, while Progressive Distillation~\citep{salimans2022progressive, frans2025one} transfers a multi-step teacher trajectory to a few-step student model. 
These approaches substantially improve sampling efficiency, although reducing the number of denoising steps may introduce a trade-off between acceleration and generation fidelity. 
Quantization methods, such as Q-Diffusion~\citep{li2023q, chen2025q}, instead reduce the computational cost of individual denoising steps using low-precision weights and activations, with their practical efficiency depending partly on hardware support for low-precision operators.
Orthogonal to these approaches, cache-based methods exploit redundancy across adjacent denoising steps by reusing or predicting intermediate computations. 
In this work, we focus on this cache-based acceleration paradigm.

\paragraph{Cache-Based Diffusion Acceleration.}
Cache-based methods exploit cross-step redundancy in diffusion models by reusing intermediate features across neighboring denoising steps~\citep{zou2025toca,li2024fasterdiffusion,chen2024deltadit}. 
Early methods such as DeepCache~\citep{ma2024deepcache} reuse high-level U-Net features, while later approaches, including TeaCache~\citep{liu2025teacache} and SeaCache~\citep{chung2026seacache}, adapt refresh schedules according to temporal or spectral feature variation. 
Recent approaches improve skipped-computation approximations through feature prediction~\citep{chen2026svdcache}: TaylorSeer~\citep{liu2025taylorseer} uses Taylor expansion, DiCache~\citep{bu2026dicache} employs lightweight online probes for adaptive scheduling and cache-trajectory alignment, and FoCa~\citep{zheng2026forecast} combines multi-step prediction with Heun-style calibration. 
Although these methods improve the accuracy--efficiency trade-off, they primarily focus on refresh scheduling or per-step approximation rather than the latent-state deviations that accumulate during recursive sampling. 
In contrast, RACE uses state-conditioned velocity extrapolation for reuse-step prediction and refresh-endpoint velocity residuals to estimate and correct accumulated state errors, enabling trajectory-aware correction beyond local approximation.

\section{Preliminaries}
\label{sec:preliminaries}

\paragraph{Flow matching and sampling.}
Given a data latent $x_{1}\sim p_{data}$ and independent Gaussian noise $\epsilon\sim\mathcal N(0,I)$, the linear interpolation path in flow matching is
\begin{equation}
x_t=(1-t)\epsilon+t x_{1},\qquad t\in[0,1].
\label{eq:fm-path}
\end{equation}
Thus, $t=0$ corresponds to pure noise, and $t=1$ corresponds to clean data. The target velocity field along this path is $u_t=dx_t/dt=x_{1}-\epsilon.$
A neural network $v_\theta(x_t,t)$ is trained to fit this target velocity field using the flow matching objective
\begin{equation}
\mathcal L_{\mathrm{FM}}=\mathbb E_{t,\epsilon,x_1}
\left[\left\|v_\theta(x_t,t)-u_t\right\|_2^2\right].
\label{eq:fm-objective}
\end{equation}
Given an increasing time grid $\mathcal T=\{0=t_0<\cdots<t_N=1\}$, let $\Delta t_i=t_{i+1}-t_{i}>0$ denotes the step size from $t_i$ to $t_{i+1}$, where $i \in \{0,\ldots,N-1\}$. 
The sampling process can be written as
\begin{equation}
x_{t_{i+1}}=x_{t_i}+\Delta t_i\,v_{t_i},\qquad v_{t_i}:=v_\theta(x_{t_i},t_i).
\label{eq:sampling-update}
\end{equation}

\paragraph{Cache refresh and reuse.}
Cache scheduling determines when to use the full network computation and when to approximate its output using cached observations~\citep{liu2025teacache,chung2026seacache}. 
In particular, the full network computation steps are referred to as \emph{refresh steps}, and the intermediate steps that use approximations are \emph{reuse steps}. 
In the residual-reuse framework, Transformer blocks $\mathcal F$ take the hidden features $z$ of state $x$ as input,  and $\mathcal P$ projects the output of Transformer blocks into velocity.
At refresh step $a$, the residual $r_a=\mathcal F(z_a)-z_a$ is calculated and cached.
At the subsequent reuse step $i$, the output of Transformer blocks is approximated as the sum of the cached residual $r_a$ and hidden features $z_i$, where $z_i$ is simply the embedding of states $x_i$.
The approximated output is passed through the projection head $\mathcal{P}$ to obtain the velocity
\begin{equation}
\hat v_i^{\mathrm{r}}=\mathcal P(z_i+r_a).
\label{eq:residual-reuse}
\end{equation}
This framework assumes that the feature residual $r_a$ is consistent among certain reuse steps, and thus accelerates the  prediction of velocity by approximating the output of Transformer blocks with the fixed feature residual and the current hidden features.

\section{Method: RACE}
\label{sec:method}

\begin{figure}[t]
    \centering
    \includegraphics[width=\linewidth]{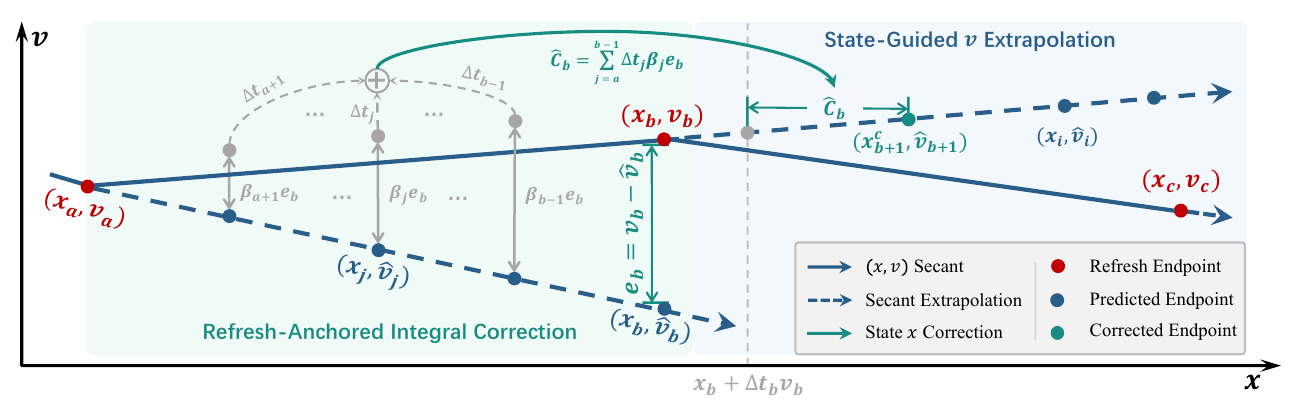}
    \vspace{-12pt}
    \caption{\textbf{Overview of RACE}. Left: At refresh step $b$, the velocity $v_b$ is obtained from the full network computation. The discrepancy of $v_b$ and the approximated velocity $\hat v_b$ is defined as the velocity error $e_b$. 
    Thus, the intermediate errors $e_j\approx\beta_j e_b$, where  $j \in [a,b)$, can be estimated to adjust the state deviation. 
    Right: the observed state–velocity pairs at refresh steps $a$ and $b$ define a secant in $(x,v)$ space, along which $\hat v_i$ is extrapolated using the current state $x_i$.}
    \label{fig:framework}
    \vspace{-12pt}
\end{figure}

Our RACE framework studies the task of state-guided velocity estimation and state correction in reuse steps.
As illustrated in Fig.~\ref{fig:framework}, we explore the relations of state-velocity pairs in local time intervals and propose the \textit{State-Guided Velocity Extrapolation} (SGVE) to estimate velocity $\hat v_i$ based on information of preceding refresh steps $a$ and $b$ (Sec.~\ref{sec:extrapolation}).
To mitigate the historical errors of velocity estimation, we adjust the state of the first reuse step after each refresh step by \textit{Refresh-Anchored Integral Correction} (RAIC) strategy (Sec.~\ref{sec:correction}). 
Overall, the refresh step acts as the anchor for future velocity estimation and a basis for past state correction.

\subsection{State-Guided Velocity Extrapolation}
\label{sec:extrapolation}

\begin{figure}[t]
    \centering
    \includegraphics[width=\linewidth]{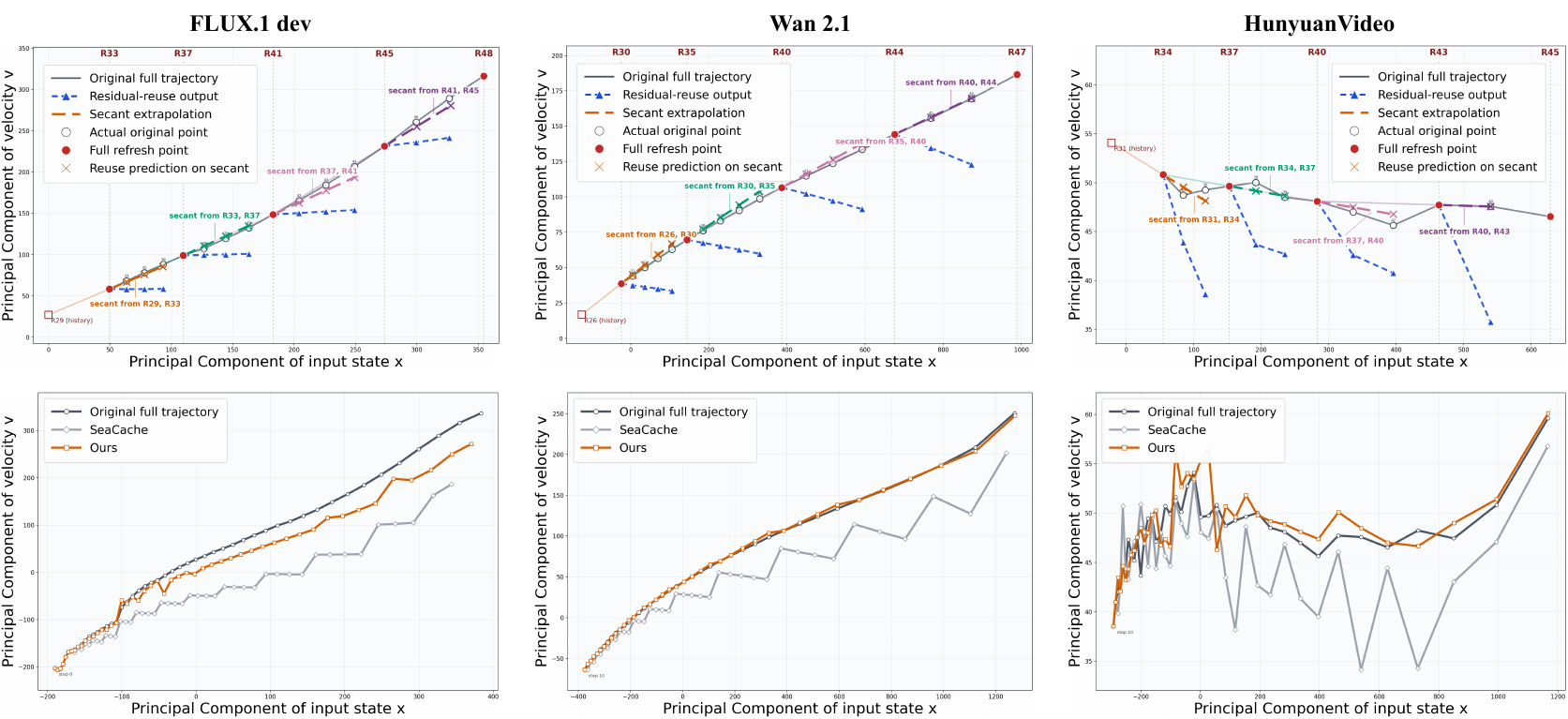}
    \vspace{-12pt}
    \caption{Local state--velocity relationships and trajectory comparisons. Top: the velocity outputs of residual reuse gradually deviate from full computation within reuse intervals, whereas secants constructed from previous refresh points better track subsequent velocity changes. Bottom: sampling trajectories of full computation, SeaCache with residual reuse, and RACE.}
    \label{fig:state-velocity}
    \vspace{-12pt}
\end{figure}

The residual-reuse framework estimates the output of Transformer blocks under the assumption of fixed feature residual among local time intervals. 
However, the estimated velocities at the reuse steps gradually diverge from the trajectory of full network computations, as illustrated in the top row of Fig.~\ref{fig:state-velocity}.
To analyze this observation, let $s_i=\mathcal F_i(z_i)$ denotes the output features after full computation for reuse step $i \in (b,c)$, and we can get the ``real'' residual $r_i = s_i - z_i$. 
When accelerating, the residual-reuse approach approximates this output feature as $\tilde s_i=z_i+r_b$, which introduces an error $\Delta s_i=r_b-r_i$ before being input into the output head $\mathcal{P}$. 
Therefore, the local first-order expansion of the output head gives
\begin{equation}
\hat v_i^{\mathrm{r}}-v_i
= \mathcal{P}(\hat s_i) - \mathcal{P}(s_i)
\approx J_{\mathcal P_i}(s_i)\,\Delta s_i,
\label{eq:head-error}
\end{equation}
where $J_{\mathcal P_i}$ is the Jacobian of the output head \textit{w.r.t.} its hidden input features, and $\hat v_i^r$ is the approximated velocity.
The robustness of output head to mismatched features may impact the magnitude of this error. 
This mismatch along high-gain directions of $J_{\mathcal P_i}$ may be amplified and affect the next state.
See Appendix~\ref{app:residual-reuse} for details.

We claim that the residual consistency is a loose constraint to caching acceleration for two reasons.
First of all, the hidden features at refresh step are contaminated by the accumulated errors in the previous velocity estimation.
Second, a single refresh step cannot provide enough information to identify a straight trajectory.
In our method, we explore the relations of multiple endpoints in the generation trajectory for velocity estimation and reveal the linear relation of state-velocity pairs.
In the top row of Fig.~\ref{fig:state-velocity}, we extract and present the first principal component of states and velocities along the generation trajectory (refer to Appendix~\ref{app:additional-components} for more results).
The outcome demonstrates that the secant of two adjacent refresh steps can near-linearly approximate the distribution of subsequent state-velocity points.
We therefore propose to extrapolate the velocity according to the displacement of local states.
Using the calculated state–velocity pairs at refresh steps $a$ and $b$ where $b >a$, we define the anchored state and velocity displacement as
\begin{equation}
\Delta x_{ba}=x_b-x_a,\qquad
\Delta v_{ba}=v_b-v_a.
\label{eq:increments}
\end{equation}

Motivated by the property of local linearity, the displacements of state $x_i$ and velocity $v_i$ at reuse step $i$ to preceding refresh step $b$ can be approximated by the same factor $\lambda_i$. For one-dimensional linear extrapolation, we have
\[
\lambda_i=\frac{x_i-x_b}{\Delta x_{ba}}=\frac{v_i-v_b}{\Delta v_{ba}}.
\]
At the high-dimensional manifold, the state-velocity pairs in the generation trajectory approximately follow the same linear relation. 
We therefore fit $x_i-x_b\approx\lambda_i\Delta x_{ba}$ to obtain $\lambda_i$ by least squares:
\begin{equation}
\begin{aligned}
\lambda_i&=\underset{\lambda\in\mathbb R}{\arg\min}\left\|(x_i-x_b)-\lambda\Delta x_{ba}\right\|_2^2\\
         &=\frac{\langle\Delta x_{ba},x_i-x_b\rangle}{\|\Delta x_{ba}\|_2^2}.
\end{aligned}
\vspace{-5pt}
\label{eq:state-projection}
\end{equation}


In this way, the estimated velocity at reuse step $i$ is obtained via:
\begin{equation}
\begin{aligned}
\hat v_i&=v_b+\lambda_i\Delta v_{ba} \\
&=v_b+\frac{\langle\Delta x_{ba},x_i-x_b\rangle}{\|\Delta x_{ba}\|_2^2}\,\Delta v_{ba}.
\end{aligned}
\label{eq:velocity-extrapolation}
\end{equation}
Under the same sampling and refresh paradigm, TaylorSeer~\citep{liu2025taylorseer} uses time intervals shared among all entries to extrapolate velocities. 
In our framework, $\lambda_i$ is determined by the current state of each entry, allowing prediction at reuse step adapting to the sample-specific local trajectories without any network calculation and cumbersome hyper-parameter tuning. 
In implementation, when only one previous refresh point $a$ is available, the predictor returns $v_a$ for subsequent reuse steps.

\subsection{Refresh-Anchored Integral Correction}
\label{sec:correction}

As caching acceleration inevitably incurs approximation error, the input state at a refresh step is disrupted by the displacement from preceding reuse steps. 
Therefore, we propose to estimate the integral compensation at refresh step to mitigate the state error accumulated over the preceding reuse interval.
This compensation is then used to adjust the state update at refresh step.

Specifically, we correct for the state error accumulated over $(a,b)$ at refresh step $b$.
Let $\hat v_j$ denote the estimated velocity at reuse step $j$ where $j \in (a, b)$, and $e_j=v_\theta(x_j,t_j)-\hat v_j$ is the velocity error, where $\hat v_j$ is approximately estimated.
Therefore, the state displacement at step $j$ is $\Delta t_j e_j$, and these displacements accumulate through subsequent updates.

As illustrated on the left of Fig.~\ref{fig:framework}, let $x^c_j$ denote the state after incorporating the error-induced displacements within the current interval. 
The estimated secant is consistent with the full network computation at the starting point of local interval $[a,b]$, that is, $x^c_a=x_a$ and $e_a = 0$. 
Starting from $x^c_a=x_a$, the discrete sampling update in Eq.~(\ref{eq:sampling-update}) accumulates these displacements on top of the original states:
\begin{equation}
\begin{aligned}
x^c_{j+1} &=x^c_j+\Delta t_j\,(\hat v_j + e_j),\\
&=x^c_j+(x_{j+1}-x_j)+\Delta t_j\, e_j,\\
x^c_{j+1}-x_{j+1}
&=(x^c_j-x_j)+\Delta t_j\, e_j,
\qquad j=a,\ldots,b-1.
\end{aligned}
\label{eq:correction-recurrence}
\end{equation}
Expanding this recurrence equation to refresh step $b$ yields cumulative correction:

\begin{equation}
C_b
:=x^c_b-x_b
=\sum_{j=a}^{b-1}\Delta t_j\,e_j
\label{eq:exact-correction}
\end{equation}

However,  velocity errors within the interval cannot be directly observed during reuse steps. 
We design a strategy of error estimation under the constraints of two consecutive refresh steps. 
First, we calculate the velocity error of the refresh step $e_b = v_b - \hat v_b$, which indicates the deviation between full network computation and velocity extrapolation.
Then, to estimate the velocity error within the interval using this refresh endpoint error, we define the normalized interval coordinate as




\begin{equation}
\beta_j=\frac{t_j-t_a}{t_b-t_a},\qquad
\beta_a=0,\quad\beta_b=1.
\label{eq:interval-coordinate}
\end{equation}

\begin{figure}[t]
    \centering
    \includegraphics[width=\linewidth]{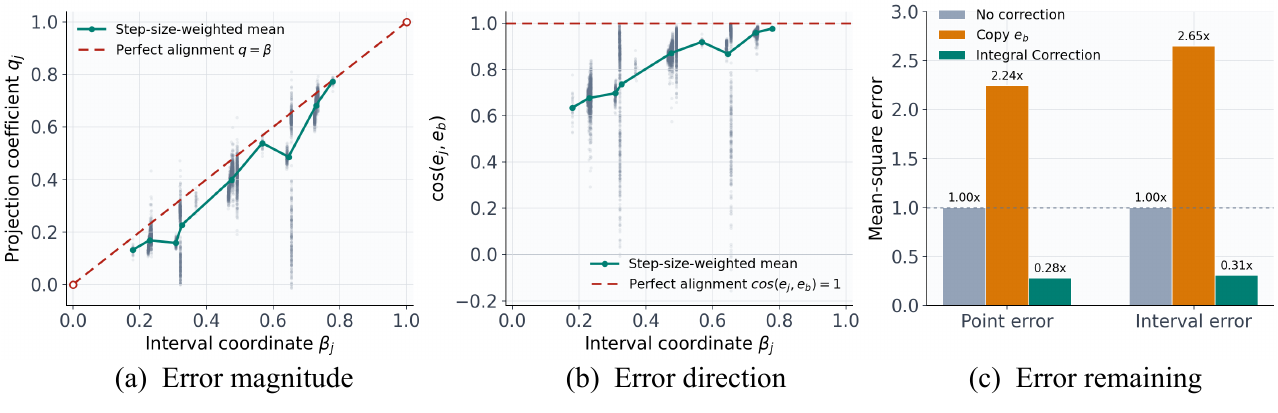}
    \vspace{-12pt}
    \caption{The errors of velocity extrapolation within reuse intervals for FLUX.1-dev on DrawBench: (a) the projection coefficient of the current error $e_j$ onto the direction of the refresh-endpoint error $e_b$ versus interval coordinate $\beta_j$; (b) the direction between current error $e_j$ and the refresh-endpoint error $e_b$; (c) mean-square errors for no correction, direct reuse of the refresh-endpoint error, and the Integral Correction, evaluated for both pointwise and interval accumulation.}
    \label{fig:error-structure}
    \vspace{-12pt}
\end{figure}

Fig.~\ref{fig:error-structure}(a) shows that the projection coefficient $q_j=\langle e_j,e_b\rangle/\|e_b\|_2^2$ generally equals $\beta_j$. 
Fig.~\ref{fig:error-structure}(b) shows directional alignment between interior errors $e_j$ and refresh-endpoint error $e_b$. 
Therefore, we approximate $e_j\approx\beta_j e_b$ by scaling the refresh-endpoint error $e_b$ with the normalized interval coordinate $\beta_j$, which captures the growth of errors within the reuse interval. 
Substituting this approximation into Eq.~(\ref{eq:exact-correction}) gives

\begin{equation}
C_b \approx \hat C_b
=\left(\sum_{j=a}^{b-1}\Delta t_j\beta_j\right)e_b.
\label{eq:estimated-correction}
\end{equation}


The integral covers only steps $a,\ldots,b-1$ since refresh step $b$ already uses the velocity $v_b$ from a full network evaluation. 
Fig.~\ref{fig:error-structure}(c) presents the effectiveness of our proposed error estimation.
Specifically, the mean-square error of the integral correction from this linear endpoint error approximation is $0.31$ times that of the no-correction baseline, while directly reusing the refresh-endpoint error yields $2.65$ times the baseline error. 
Appendix~\ref{app:raic-error} provides more details about error analysis.  

Following Eq.~(\ref{eq:sampling-update}) and Eq.~(\ref{eq:exact-correction}), we add $\hat C_b$ to the original refresh-step update:

\begin{equation}
x^c_{b+1}
=x^c_b+\Delta t_bv_b
\approx x_b+\Delta t_bv_b+\hat C_b.
\label{eq:corrected-update}
\end{equation}

Importantly, $v_b$ is evaluated from $x_b$ before the correction.
After $e_b$ is observed, the refresh step $b$ acts as an anchor for displacement correction.
Therefore, this strategy is named Refresh-Anchored Integral Correction (RAIC). 
The bottom row of Fig.~\ref{fig:state-velocity} shows that, for the illustrated trajectories, SeaCache with residual reuse exhibits noticeable accumulated deviations, while RACE armed with SGVE and RAIC, generates better estimated result closer to the full-computation trajectory.



\section{Experiments}
\label{sec:experiments}

\begin{table}[t]
\setlength{\abovecaptionskip}{0pt}
\centering
\caption{Quantitative comparison on FLUX.1-dev and MiniMax-H3.}
\label{tab:flux-h3-results}
\label{tab:flux-results}
\label{tab:h3-results}
\begingroup
\setlength{\tabcolsep}{0.6pt}
\renewcommand{\arraystretch}{1.16}
\fontsize{8pt}{9pt}\selectfont
\def\fluxhresultrows{%
\toprule
& \multicolumn{6}{c}{\textbf{FLUX.1-dev}} & \multicolumn{6}{c}{\textbf{MiniMax-H3}} \\
\cmidrule(lr){2-7}\cmidrule(l){8-13}
Method & Param. & Latency (s) & TFLOPs & PSNR $\uparrow$ & LPIPS $\downarrow$ & SSIM $\uparrow$ &
Param. & Latency (s) & TFLOPs & PSNR $\uparrow$ & LPIPS $\downarrow$ & SSIM $\uparrow$ \\
\midrule
Original & -- & 7.8 & 1861 & -- & -- & -- & -- & 132.5 & 31294 & -- & -- & -- \\
25 steps & -- & 3.9 & 930 & 17.54 & 0.302 & 0.740 & -- & 81.0 & 16215 & 17.78 & 0.340 & 0.643 \\
15 steps & -- & 2.4 & 558 & 15.36 & 0.414 & 0.663 & -- & 61.3 & 9925 & 15.70 & 0.435 & 0.583 \\
\midrule
TeaCache & $\delta=0.3$ & 4.2 & 969 & 21.18 & 0.184 & 0.819 & $\delta=0.23$ & 68.9 & 15123 & 18.66 & 0.302 & 0.667 \\
TaylorSeer & $\mathcal{S}=3$ & 3.7 & 831 & 24.65 & 0.126 & 0.875 & $\mathcal{S}=2$ & \textbf{73.3} & 16966 & 18.90 & 0.291 & 0.650 \\
SenCache & $\varepsilon=0.26$ & 3.8 & 807 & 27.49 & 0.079 & 0.913 & $\varepsilon=0.37$ & 74.6 & 15436 & 23.47 & 0.157 & 0.808 \\
DiCache & $\delta=0.1$ & 3.8 & 866 & 27.62 & 0.059 & 0.932 & $\delta=0.07$ & 74.4 & 15484 & 22.28 & 0.190 & 0.761 \\
SeaCache & $\delta=0.3$ & \textbf{3.6} & \textbf{777} & 27.03 & 0.086 & 0.906 & $\delta=0.28$ & 74.9 & 15584 & 23.34 & 0.173 & 0.782 \\
\rowcolor[HTML]{EDF2F7}
\textbf{RACE} & $\delta=0.3$ & \textbf{3.6} & \textbf{777} & \textbf{30.26} & \textbf{0.051} & \textbf{0.938} & $\delta=0.28$ & 73.4 & \textbf{15329} & \textbf{25.16} & \textbf{0.129} & \textbf{0.820} \\
\midrule
TeaCache & $\delta=0.6$ & 2.5 & 559 & 17.24 & 0.339 & 0.701 & $\delta=0.42$ & 56.2 & 10177 & 17.34 & 0.357 & 0.630 \\
TaylorSeer & $\mathcal{S}=5$ & 2.7 & 521 & 19.85 & 0.222 & 0.777 & $\mathcal{S}=4$ & 56.1 & 10177 & 13.95 & 0.584 & 0.509 \\
SenCache & $\varepsilon=0.88$ & 2.5 & 570 & 19.53 & 0.251 & 0.766 & $\varepsilon=2.20$ & 55.9 &  10176 & 17.74 & 0.336 & 0.640 \\
DiCache & $\delta=0.4$ & 2.5 & 572 & 21.58 & 0.167 & 0.827 & $\delta=0.31$ & 53.2 & \textbf{8942} & 17.87 & 0.314 & 0.655 \\
SeaCache & $\delta=0.6$ & \textbf{2.4} & \textbf{484} & 21.26 & 0.213 & 0.807 & $\delta=0.55$ & 53.1 & 9392 & 17.69 & 0.348 & 0.642 \\
\rowcolor[HTML]{EDF2F7}
\textbf{RACE} & $\delta=0.6$ & \textbf{2.4} & \textbf{484} & \textbf{22.92} & \textbf{0.150} & \textbf{0.848} & $\delta=0.55$ & \textbf{52.1} & 9281 & \textbf{19.72} & \textbf{0.254} & \textbf{0.695} \\
\bottomrule
}
\setbox0=\hbox{\begin{tabular}{@{}l*{12}{c}@{}}\fluxhresultrows\end{tabular}}
\dimen0=\dimexpr\linewidth-\wd0\relax
\divide\dimen0 by 24
\advance\tabcolsep by \dimen0
\begin{tabular}{@{}l*{12}{c}@{}}
\fluxhresultrows
\vspace{-15pt}
\end{tabular}
\endgroup
\end{table}

\subsection{Experimental Setup}
\label{sec:exp_setup}

\paragraph{Models.}
We evaluate RACE on various generation models.
For text-to-image generation, we use FLUX.1-dev\citep{blackforestlabs2024flux} at a resolution of $1024\times1024$.
For text-to-video generation, we evaluate Wan 2.1\citep{wan2025wan} with 65 frames at $480\times832$, HunyuanVideo\citep{kong2024hunyuanvideo} with 65 frames at $480\times640$, and MiniMax-H3\citep{minimax2026h3} with 124 frames at $960\times544$.

\paragraph{Baselines.}
We compare RACE with representative cache-based acceleration methods, including TeaCache~\citep{liu2025teacache}, SeaCache~\citep{chung2026seacache}, SenCache~\citep{haghighi2026sencache}, TaylorSeer~\citep{liu2025taylorseer}, and DiCache~\citep{bu2026dicache}. 
For a fair comparison, when a baseline does not provide hyper-parameters for the target budgets, we perform grid search. 
\vspace{-5pt}

\paragraph{Evaluation protocol and metrics.}
We perform inference on DrawBench~\citep{saharia2022photorealistic} for image generation and Vbench~\citep{huang2024vbench} for video generation under different computation budgets ($\approx50\%$ and $\approx30\%$). 
We use identical prompts and seeds across methods on a single NVIDIA B200 GPU.
PSNR, LPIPS and SSIM are computed with references from the original model. 
Efficiency is evaluated using TFLOPs and latency in seconds without text encoder and VAE. 
\vspace{-5pt}

\subsection{Quantitative Results}
\label{sec:quantitative_results}

\paragraph{Image Generation.}
\label{sec:image_results}

Tab.~\ref{tab:flux-results} (left) shows that RACE achieves the best reference fidelity on FLUX.1-dev at both budgets.
Compared with SeaCache, RACE improves all three fidelity metrics at the same computational cost and latency, highlighting the benefit of combining state-guided prediction with accumulated-error correction.
\vspace{-5pt}

\paragraph{Video Generation.}
\label{sec:video_results}

On MiniMax-H3 (Tab.~\ref{tab:h3-results}, right), RACE improves all metrics over SeaCache~\citep{chung2026seacache} at both budgets.
On Wan 2.1 and HunyuanVideo (Tab.~\ref{tab:video-results}), RACE outperforms the reported baselines across all three fidelity metrics in both settings.
For both models, these gains over SeaCache come at the same computational cost and nearly unchanged latency.
Together, the results support RACE's applicability across different video resolutions and sequence lengths.

\begin{table}[t]
\setlength{\abovecaptionskip}{0pt}
\centering
\caption{Quantitative comparison on Wan 2.1 and HunyuanVideo.}
\label{tab:video-results}
\begingroup
\setlength{\tabcolsep}{0.6pt}
\renewcommand{\arraystretch}{1.16}
\fontsize{8pt}{9pt}\selectfont
\def\videoresultrows{%
\toprule
& \multicolumn{6}{c}{\textbf{Wan 2.1 1.3B}} & \multicolumn{6}{c}{\textbf{HunyuanVideo}} \\
\cmidrule(lr){2-7}\cmidrule(l){8-13}
Method & Param. & Latency (s) & TFLOPs & PSNR $\uparrow$ & LPIPS $\downarrow$ & SSIM $\uparrow$ &
Param. & Latency (s) & TFLOPs & PSNR $\uparrow$ & LPIPS $\downarrow$ & SSIM $\uparrow$ \\
\midrule
Original & -- & 54.5 & 9934 & -- & -- & -- & -- & 78.9 & 14703 & -- & -- & -- \\
25 steps & -- & 27.8 & 4967 & 14.78 & 0.379 & 0.583 & -- & 42.1 & 7351 & 20.12 & 0.255 & 0.717 \\
15 steps & -- & 17.2 & 2980 & 13.28 & 0.476 & 0.511 & -- & 27.4 & 4411 & 17.25 & 0.375 & 0.633 \\
\midrule

TeaCache & $\delta\! =\! 0.09$ & 31.5 & 4967 & 23.53 & 0.112 & 0.839 & $\delta\! =\! 0.12$ & 43.1 & 7317 & 23.55 & 0.166 & 0.808 \\

TaylorSeer & $\mathcal{S}=2$ & 32.6 & 5166 & 18.38 & 0.241 & 0.712 & $\mathcal{S}=2$ & 46.9 & 7645 & 24.93 & 0.137 & 0.836 \\

SenCache & $\varepsilon\! =\! 0.01$ & 31.7 & 4959 & 29.62 & 0.048 & 0.936 & $\varepsilon\! =\! 0.28$ & 41.0 & 7272 & 30.19 & 0.067 & 0.907 \\

DiCache & $\delta\! =\! 0.10$ & 28.2 & 4808 & 27.23 & 0.056 & 0.905 & $\delta\! =\! 0.065$ & 40.8 & 7221 & 32.40 & 0.047 & 0.930 \\

SeaCache & $\delta\! =\! 0.20$ & \textbf{27.2} & \textbf{4769} & 29.38 & 0.043 & 0.931 & $\delta\! =\! 0.26$ & 40.9 & 7060 & 32.44 & 0.048 & 0.930 \\

\rowcolor[HTML]{EDF2F7}
\textbf{RACE} & $\delta\! =\! 0.20$ & 27.3 & \textbf{4769} & \textbf{31.15} & \textbf{0.022} & \textbf{0.951} & $\delta\! =\! 0.26$ & \textbf{40.7} & \textbf{7060} & \textbf{35.71} & \textbf{0.027} & \textbf{0.952} \\

\midrule

TeaCache & $\delta\! =\! 0.20$ & 22.0 & 3581 & 19.16 & 0.244 & 0.720 & $\delta\! =\!0.24$ & 27.7 & 4422 & 20.17 & 0.267 & 0.722\\

TaylorSeer & $\mathcal{S}=4$ & 21.8 & 3580 & 14.20 & 0.440 & 0.561 & $\mathcal{S}=4$ & 29.0 & \textbf{4413} & 20.75 & 0.232 & 0.737 \\

SenCache & $\varepsilon\! =\! 0.10$ & 23.7 & \textbf{3167} & 21.66 & 0.194 & 0.782 & $\varepsilon\! =\!0.60$ & 27.0 & 4530 & 24.30 & 0.162 & 0.816 \\

DiCache & $\delta\! =\! 0.20$ & 23.0 & 3203 & 23.63 & 0.101 & 0.846 & $\delta\! =\!0.31 $ & 26.6 & 4495 & 25.71 & 0.144 & 0.842 \\

SeaCache & $\delta\! =\! 0.35$ & \textbf{19.8} & 3378 & 23.53 & 0.119 & 0.828 & $\delta\! =\!0.50$ & 26.4 & 4452 & 24.79 & 0.151 & 0.827 \\

\rowcolor[HTML]{EDF2F7}
\textbf{RACE} & $\delta\! =\! 0.35$ & \textbf{19.8} & 3378 & \textbf{24.40} & \textbf{0.088} & \textbf{0.854} & $\delta\! =\! 0.50$ & \textbf{26.4} & 4454 & \textbf{26.98} & \textbf{0.108} & \textbf{0.864} \\

\bottomrule
}

\setbox0=\hbox{\begin{tabular}{@{}l*{12}{c}@{}}\videoresultrows\end{tabular}}
\dimen0=\dimexpr\linewidth-\wd0\relax
\divide\dimen0 by 24
\advance\tabcolsep by \dimen0
\begin{tabular}{@{}l*{12}{c}@{}}
\videoresultrows
\end{tabular}
\endgroup
\end{table}

\begin{figure}[h]
    \centering
    \vspace{-5pt}
    \includegraphics[width=0.9\linewidth]{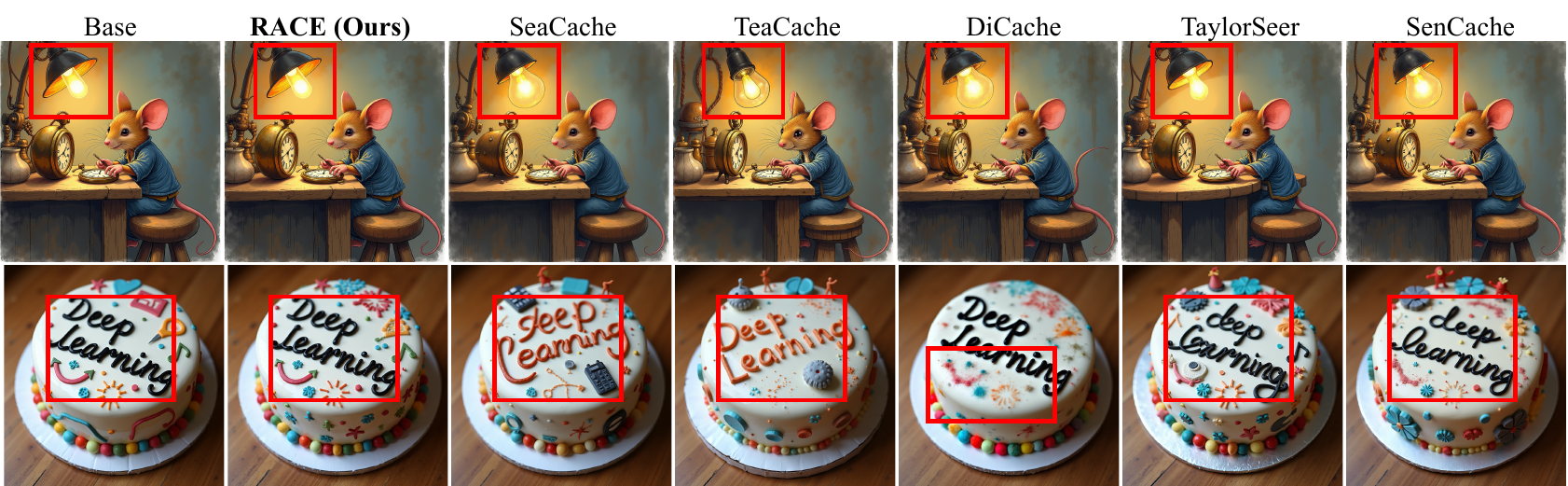}
    \caption{Qualitative comparisons of various methods on FLUX.1-dev.}
    \label{fig:flux-qualitative}
\end{figure}

\begin{figure}[!htbp]
    \centering
    \vspace{-5pt}
    \includegraphics[width=0.9\linewidth]{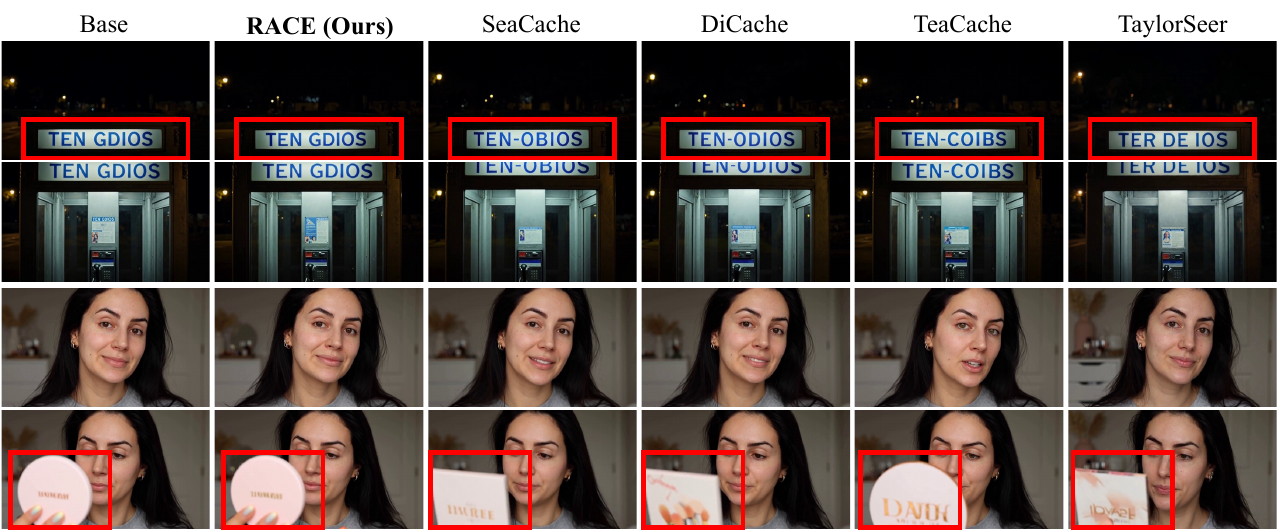}
    \caption{Qualitative comparisons of various methods on MiniMax-H3.}
    \label{fig:h3-qualitative}
\end{figure}

\subsection{Qualitative Results}
\label{sec:qualitative_results}

On FLUX.1-dev (Fig.~\ref{fig:flux-qualitative}), RACE better retains details, while competing methods exhibit local artifacts. MiniMax-H3 frames in Fig.~\ref{fig:h3-qualitative} show that RACE better preserves lettering and object structure, while other methods alter text or introduce geometric distortions. 
Together, these examples complement the quantitative results, demonstrating closer agreement with the full-computation reference across image and video generation; see Appendix~\ref{app:more_vis} for additional visualizations.


\subsection{Ablation Studies}
\label{sec:ablation}

\definecolor{ablationhighlight}{HTML}{EDF2F7}

We evaluate RACE on DrawBench with FLUX.1-dev, using 50 sampling steps, $1024\times1024$ resolution, BF16 precision, and a guidance scale of 3.5.

\begin{table}[!htb]
    \vspace{-3pt}
    \centering
    \setlength{\abovecaptionskip}{0pt}
    \setlength{\belowcaptionskip}{0pt}
    \begin{minipage}[t]{0.49\linewidth}
        \caption{Adaptable to different cache schedulers.}
        \label{tab:ablation-scheduler}
    \end{minipage}\hfill
    \begin{minipage}[t]{0.49\linewidth}
        \caption{Effect of different approximations.}
        \label{tab:ablation-prediction}
    \end{minipage}
    \par\nointerlineskip
    \begin{minipage}[t]{0.49\linewidth}
        \centering
        \footnotesize
        \setlength{\tabcolsep}{2pt}
        \renewcommand{\arraystretch}{1.12}
\begin{tabularx}{\linewidth}{>{\raggedright\arraybackslash}Xrrrr}
\toprule
Scheduler & \shortstack{ TFLOPs} & \shortstack{PSNR $\uparrow$} & \shortstack{LPIPS $\downarrow$} & \shortstack{SSIM $\uparrow$} \\
\midrule
TeaCache & 914 & 21.87 & 0.176 & 0.824 \\
EasyCache & 873 & 30.61 & 0.039 & 0.951 \\
SenCache & 946 & 32.62 & 0.031 & 0.959 \\
\rowcolor{ablationhighlight}
SeaCache & 931 & \textbf{32.96} & \textbf{0.029} & \textbf{0.962} \\
\bottomrule
\end{tabularx}
    \end{minipage}\hfill
    \begin{minipage}[t]{0.49\linewidth}
        \centering
        \footnotesize
        \setlength{\tabcolsep}{2pt}
        \renewcommand{\arraystretch}{1.12}
\begin{tabularx}{\linewidth}{>{\raggedright\arraybackslash}Xrrrr}
\toprule
Variant & \shortstack{ TFLOPs} & \shortstack{PSNR $\uparrow$} & \shortstack{LPIPS $\downarrow$} & \shortstack{SSIM $\uparrow$} \\
\midrule
Residual reuse & 931 & 31.85 & 0.036 & 0.954 \\
TaylorSeer & 931 & 31.69 & 0.031 & 0.912 \\
DCTA & 941 & 32.28 & 0.030 & 0.960 \\
\rowcolor{ablationhighlight}
SGVE & 931 & \textbf{32.96} & \textbf{0.029} & \textbf{0.962} \\
\bottomrule
\end{tabularx}
    \end{minipage}
\end{table}

\begin{figure}[!t]
    \centering
    \includegraphics[width=\linewidth]{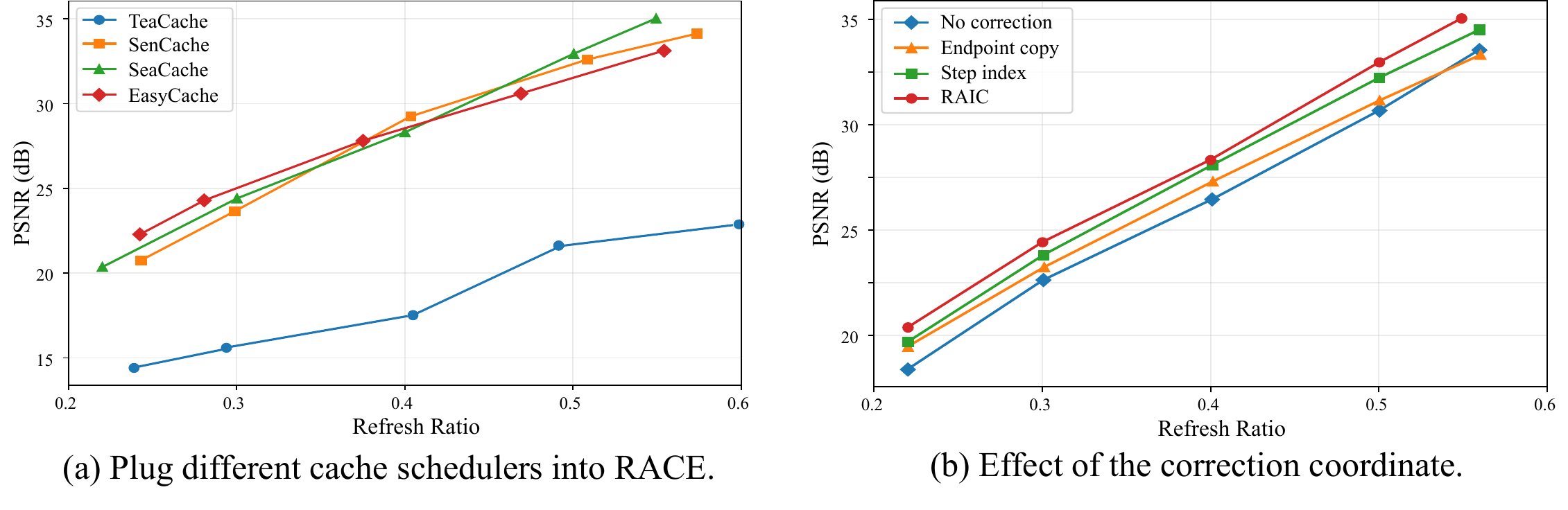}
    \vspace{-16pt}
    \caption{PSNR-refresh ratio trade-off of various cache schedulers and correction coordinates.}
    \label{fig:ablation-scheduler}
    \vspace{-5pt}
\end{figure}

\vspace{-5pt}
\paragraph{Compatibility with cache scheduling.}
We combine RACE with TeaCache~\citep{liu2025teacache}, EasyCache~\citep{zhou2025easycache}, SenCache~\citep{haghighi2026sencache}, and SeaCache~\citep{chung2026seacache}.
At comparable compute, SeaCache achieves the best fidelity at the operating points in Tab.~\ref{tab:ablation-scheduler}, while EasyCache and SenCache remain competitive at lower refresh ratios (Fig.~\ref{fig:ablation-scheduler}(a)).
Therefore, we use SeaCache as the default cache scheduler.

\vspace{-5pt}
\paragraph{SGVE versus alternative approximations.}
With RAIC fixed, we compare SGVE with residual reuse~\citep{liu2025teacache}, TaylorSeer's~\citep{liu2025taylorseer} first-order rule adapted to final velocities, and DiCache's~\citep{bu2026dicache} Dynamic Cache Trajectory Alignment (DCTA).
As demonstrated in Tab.~\ref{tab:ablation-prediction}, SGVE achieves the best fidelity across all three metrics, improving PSNR by 1.27\,dB over the adapted TaylorSeer and 0.68\,dB over DCTA.
These results support conditioning the extrapolation scale on each sample’s evolving state, rather than determining it solely from sampling-time intervals.
SGVE obtains the guidance directly from the sampler state without additional network computation.

\vspace{-5pt}
\paragraph{Effect of the correction coordinate.}
With SGVE fixed, we compare no correction, endpoint copy ($\widehat e_j=e_b$), step-index scaling ($\widehat e_j=\frac{j-a}{b-a}e_b$), and RAIC in Tab.~\ref{tab:ablation-correction}.
Endpoint copy and step-index scaling improve over no correction, but RAIC further improves PSNR by 1.03\,dB over step-index scaling.
This gain supports modeling residual growth according to progress in sampling time, rather than assuming equal growth per sampling step.
Fig.~\ref{fig:ablation-scheduler}(b) compares these correction variants across refresh ratios.
On nonuniform grids, Eq.~(\ref{eq:interval-coordinate}) measures progress in integration time rather than step count, aligning the residual model with the state displacement being corrected.

\begin{table}[H]
    \centering
    \setlength{\abovecaptionskip}{0pt}
    \setlength{\belowcaptionskip}{0pt}
    \begin{minipage}[t]{0.49\linewidth}
        \vspace{0pt}
        \caption{Effect of the correction coordinate.}
        \label{tab:ablation-correction}
    \end{minipage}\hfill
    \begin{minipage}[t]{0.49\linewidth}
        \vspace{0pt}
        \caption{Components ablation.}
        \label{tab:ablation-components}
    \end{minipage}
    \par\nointerlineskip
    \begin{minipage}[t]{0.49\linewidth}
        \centering
        \footnotesize
        \setlength{\tabcolsep}{2pt}
        \renewcommand{\arraystretch}{1.12}
\begin{tabularx}{\linewidth}{>{\raggedright\arraybackslash}Xrrrr}
\toprule
Variant & \shortstack{ TFLOPs} & \shortstack{PSNR $\uparrow$} & \shortstack{LPIPS $\downarrow$} & \shortstack{SSIM $\uparrow$} \\
\midrule
No correction & 931 & 31.38 & 0.036 & 0.952 \\
Endpoint copy & 931 & 31.85 & 0.035 & 0.955 \\
Step index & 931 & 31.93 & 0.031 & 0.958 \\
\rowcolor{ablationhighlight}
RAIC & 931 & \textbf{32.96} & \textbf{0.029} & \textbf{0.962} \\
\bottomrule
\end{tabularx}
    \end{minipage}\hfill
    \begin{minipage}[t]{0.49\linewidth}
        \centering
        \footnotesize
        \setlength{\tabcolsep}{2pt}
        \renewcommand{\arraystretch}{1.12}
\begin{tabularx}{\linewidth}{YYrrrr}
\toprule
SGVE & RAIC & \shortstack{ TFLOPs} & \shortstack{PSNR $\uparrow$} & \shortstack{LPIPS $\downarrow$} & \shortstack{SSIM $\uparrow$} \\
\midrule
$\times$ & $\times$ & 931 & 29.63 & 0.055 & 0.935 \\
$\checkmark$ & $\times$ & 931 & 31.38 & 0.036 & 0.952 \\
$\times$ & $\checkmark$ & 931 & 31.85 & 0.036 & 0.954 \\
\rowcolor{ablationhighlight}
$\checkmark$ & $\checkmark$ & 931 & \textbf{32.96} & \textbf{0.029} & \textbf{0.962} \\
\bottomrule
\end{tabularx}
    \end{minipage}
\end{table}

\vspace{-5pt}
\paragraph{Effect of SGVE and RAIC.}
As shown in Tab.~\ref{tab:ablation-components}, SGVE and RAIC individually improve PSNR by 1.75 and 2.22\,dB over residual reuse at the same compute.
RAIC remains beneficial with SGVE enabled, adding another 1.58\,dB and further improving LPIPS and SSIM.
This persistent gain supports the distinction between predicting the current velocity and compensating errors already integrated into the state: more accurate extrapolation does not make accumulated-error correction redundant.

\vspace{-5pt}
\section{Conclusion}
\label{sec:conclusion}

We presented \textbf{RACE} (Refresh-Anchored Cache), a training-free framework for cache-based diffusion acceleration that jointly addresses velocity prediction and accumulated state errors. 
SGVE uses the evolving state to guide velocity prediction, while RAIC uses refresh-endpoint velocity errors to estimate and compensate for accumulated state deviations. 
Each refresh endpoint thus serves as dual role: supporting velocity prediction and correction of errors from the preceding interval.  
RACE integrates with different cache scheduling strategies without introducing additional networks or tunable hyper-parameters. 
Extensive experiments present the importance of state-guided velocity approximation and integral error correction on the cache-based acceleration.

\FloatBarrier
\section*{AI use statement}

Generative AI tools were used for language polishing and to assist with the development of simple utility code and tests. All AI-assisted text was carefully reread by the authors, and all AI-assisted code was reviewed before being incorporated into the manuscript or Git repository. Such outputs were used only after the authors had verified them and identified no issues. The research design, interpretation of results, and all mathematical reasoning and proofs were carried out by the authors without assistance from generative AI. The authors take full responsibility for the final manuscript, code, claims, and results.

\section*{Ethics Statement}

Our work focuses on training-free inference acceleration and does not involve collecting new datasets or conducting human-subject experiments. 
RACE does not modify the underlying generative model or its training data, and therefore generally inherits the capabilities, limitations, and potential risks of the corresponding base models. 

\section*{Reproducibility Statement}

We provide the formulation and implementation details of RACE, including the complete pseudocode, together with the corresponding error analysis and online accumulation procedure.   
We report the evaluated models, resolutions, sampling settings, cache schedulers, computational budgets, hardware, evaluation datasets, and metrics. 
We will release our implementation to facilitate reproduction of the reported results and further research.

\bibliography{iclr2027_conference}

@inproceedings{liu2025teacache,
  author = {Liu, Feng and Zhang, Shiwei and Wang, Xiaofeng and Wei, Yujie and Qiu, Haonan and Zhao, Yuzhong and Zhang, Yingya and Ye, Qixiang and Wan, Fang},
  title = {Timestep Embedding Tells: It's Time to Cache for Video Diffusion Model},
  booktitle = {Proceedings of the IEEE/CVF Conference on Computer Vision and Pattern Recognition},
  pages = {7353--7363},
  month = jun,
  year = {2025}
}

@inproceedings{chung2026seacache,
  author = {Chung, Jiwoo and Hyun, Sangeek and Lee, MinKyu and Han, Byeongju and Cha, Geonho and Wee, Dongyoon and Hong, Youngjun and Heo, Jae-Pil},
  title = {{SeaCache}: Spectral-Evolution-Aware Cache for Accelerating Diffusion Models},
  booktitle = {Proceedings of the IEEE/CVF Conference on Computer Vision and Pattern Recognition},
  pages = {14283--14294},
  month = jun,
  year = {2026}
}

@inproceedings{liu2025taylorseer,
  author = {Liu, Jiacheng and Zou, Chang and Lyu, Yuanhuiyi and Chen, Junjie and Zhang, Linfeng},
  title = {From Reusing to Forecasting: Accelerating Diffusion Models with {TaylorSeers}},
  booktitle = {Proceedings of the IEEE/CVF International Conference on Computer Vision},
  pages = {15853--15863},
  month = oct,
  year = {2025}
}

@inproceedings{bu2026dicache,
  title={{DiCache}: Let Diffusion Model Determine Its Own Cache},
  author={Bu, Jiazi and Ling, Pengyang and Zhou, Yujie and Wang, Yibin and Zang, Yuhang and Lin, Dahua and Wang, Jiaqi},
  booktitle={International Conference on Learning Representations},
  volume={2026},
  pages={73778--73803},
  year={2026}
}

@article{zhou2025easycache,
  title = {Less is Enough: Training-Free Video Diffusion Acceleration via Runtime-Adaptive Caching},
  author = {Zhou, Xin and Liang, Dingkang and Chen, Kaijin and Feng, Tianrui and Chen, Xiwu and Lin, Hongkai and Ding, Yikang and Tan, Feiyang and Zhao, Hengshuang and Bai, Xiang},
  journal = {arXiv preprint arXiv:2507.02860},
  year = {2025},
}

@inproceedings{haghighi2026sencache,
  title = {{SenCache}: Accelerating Diffusion Model Inference via Sensitivity-Aware Caching},
  author = {Haghighi, Yasaman and Alahi, Alexandre},
  booktitle = {Proceedings of the IEEE/CVF Conference on Computer Vision and Pattern Recognition},
  pages = {14295--14304},
  year = {2026}
}

@inproceedings{ho2020ddpm,
  author = {Ho, Jonathan and Jain, Ajay N. and Abbeel, Pieter},
  title = {Denoising Diffusion Probabilistic Models},
  booktitle = {Advances in Neural Information Processing Systems},
  volume = {33},
  pages = {6840--6851},
  year = {2020}
}

@inproceedings{lipman2023flowmatching,
  author = {Lipman, Yaron and Chen, Ricky T. Q. and Ben-Hamu, Heli and Nickel, Maximilian and Le, Matt},
  title = {Flow Matching for Generative Modeling},
  booktitle = {International Conference on Learning Representations},
  year = {2023}
}

@inproceedings{rombach2022latentdiffusion,
  author = {Rombach, Robin and Blattmann, Andreas and Lorenz, Dominik and Esser, Patrick and Ommer, Bj{\"o}rn},
  title = {High-Resolution Image Synthesis With Latent Diffusion Models},
  booktitle = {Proceedings of the IEEE/CVF Conference on Computer Vision and Pattern Recognition},
  pages = {10684--10695},
  month = jun,
  year = {2022}
}

@inproceedings{lu2022dpmsolver,
  author = {Lu, Cheng and Zhou, Yuhao and Bao, Fan and Chen, Jianfei and Li, Chongxuan and Zhu, Jun},
  title = {{DPM-Solver}: A Fast {ODE} Solver for Diffusion Probabilistic Model Sampling in Around 10 Steps},
  booktitle = {Advances in Neural Information Processing Systems},
  volume = {35},
  pages = {5775--5787},
  year = {2022}
}

@inproceedings{ma2024deepcache,
  author = {Ma, Xinyin and Fang, Gongfan and Wang, Xinchao},
  title = {{DeepCache}: Accelerating Diffusion Models for Free},
  booktitle = {Proceedings of the IEEE/CVF Conference on Computer Vision and Pattern Recognition},
  pages = {15762--15772},
  month = jun,
  year = {2024}
}

@inproceedings{peng2026ertacache,
  author = {Peng, Xurui and Yan, Chenqian and Liu, Hong and Ma, Rui and Chen, Fangmin and Wang, Xing and Wu, Zhihua and Liu, Songwei and Lin, Mingbao},
  title = {{ERTACache}: Error Rectification and Timesteps Adjustment for Efficient Diffusion},
  booktitle = {International Conference on Learning Representations},
  year = {2026}
}

@misc{blackforestlabs2024flux,
  author = {{Black Forest Labs}},
  title = {{FLUX}},
  howpublished = {Official model and inference-code release},
  url = {https://github.com/black-forest-labs/flux},
  year = {2024}
}

@article{wan2025wan,
  title={Wan: Open and advanced large-scale video generative models},
  author={Wan, Team and Wang, Ang and Ai, Baole and Wen, Bin and Mao, Chaojie and Xie, Chen-Wei and Chen, Di and Yu, Feiwu and Zhao, Haiming and Yang, Jianxiao and others},
  journal={arXiv preprint arXiv:2503.20314},
  year={2025}
}

@article{kong2024hunyuanvideo,
  title={Hunyuanvideo: A systematic framework for large video generative models},
  author={Kong, Weijie and Tian, Qi and Zhang, Zijian and Min, Rox and Dai, Zuozhuo and Zhou, Jin and Xiong, Jiangfeng and Li, Xin and Wu, Bo and Zhang, Jianwei and others},
  journal={arXiv preprint arXiv:2412.03603},
  year={2024}
}

@misc{minimax2026h3,
  author = {{MiniMax}},
  title = {{MiniMax H3}: An Open Model Breaking the Boundaries Between Tasks and Modalities},
  howpublished = {Official model release},
  url = {https://github.com/MiniMax-AI/MiniMax-H3},
  month = jul,
  year = {2026}
}

@inproceedings{song2021ddim,
  author = {Song, Jiaming and Meng, Chenlin and Ermon, Stefano},
  title = {Denoising Diffusion Implicit Models},
  booktitle = {International Conference on Learning Representations},
  year = {2021}
}

@article{tong2026egfm,
  author = {Tong, Haoyang and He, Yu and Li, Fang and Ma, Lichen and Fu, Jingling and Chen, Dong and Chen, Zhen and Huang, Junshi and Cao, Jie},
  title = {Energy-Guided Flow Matching},
  journal = {arXiv preprint arXiv:2608.05811},
  year = {2026}
}

@article{wu2025qwenimage,
  author = {Wu, Chenfei and Li, Jiahao and Zhou, Jingren and Lin, Junyang and Gao, Kaiyuan and Yan, Kun and Yin, Sheng-ming and Bai, Shuai and Xu, Xiao and Chen, Yilei and others},
  title = {{Qwen-Image} Technical Report},
  journal = {arXiv preprint arXiv:2508.02324},
  year = {2025}
}

@inproceedings{yang2025cogvideox,
  author = {Yang, Zhuoyi and Teng, Jiayan and Zheng, Wendi and Ding, Ming and Huang, Shiyu and Xu, Jiazheng and Yang, Yuanming and Hong, Wenyi and Zhang, Xiaohan and Feng, Guanyu and others},
  title = {{CogVideoX}: Text-to-Video Diffusion Models with An Expert Transformer},
  booktitle = {International Conference on Learning Representations},
  year = {2025}
}

@inproceedings{zhao2025pab,
  author = {Zhao, Xuanlei and Jin, Xiaolong and Wang, Kai and You, Yang},
  title = {Real-Time Video Generation with Pyramid Attention Broadcast},
  booktitle = {International Conference on Learning Representations},
  volume = {2025},
  pages = {3296--3319},
  year = {2025}
}

@inproceedings{lv2025fastercache,
  author = {Lv, Zhengyao and Si, Chenyang and Song, Junhao and Yang, Zhenyu and Qiao, Yu and Liu, Ziwei and Wong, Kwan-Yee K.},
  title = {{FasterCache}: Training-Free Video Diffusion Model Acceleration with High Quality},
  booktitle = {International Conference on Learning Representations},
  volume = {2025},
  pages = {33132--33156},
  year = {2025}
}

@inproceedings{esser2024sd3,
  author = {Esser, Patrick and Kulal, Sumith and Blattmann, Andreas and Entezari, Rahim and M{\"u}ller, Jonas and Saini, Harry and Levi, Yam and Lorenz, Dominik and Sauer, Axel and Boesel, Frederic and others},
  title = {Scaling Rectified Flow Transformers for High-Resolution Image Synthesis},
  booktitle = {Proceedings of the 41st International Conference on Machine Learning},
  series = {Proceedings of Machine Learning Research},
  volume = {235},
  pages = {12606--12633},
  year = {2024}
}

@article{blattmann2023svd,
  author = {Blattmann, Andreas and Dockhorn, Tim and Kulal, Sumith and Mendelevitch, Daniel and Kilian, Maciej and Lorenz, Dominik and Levi, Yam and English, Zion and Voleti, Vikram and Letts, Adam and others},
  title = {Stable Video Diffusion: Scaling Latent Video Diffusion Models to Large Datasets},
  journal = {arXiv preprint arXiv:2311.15127},
  year = {2023}
}

@inproceedings{zou2025toca,
  author = {Zou, Chang and Liu, Xuyang and Liu, Ting and Huang, Siteng and Zhang, Linfeng},
  title = {Accelerating Diffusion Transformers with Token-wise Feature Caching},
  booktitle = {International Conference on Learning Representations},
  year = {2025}
}

@inproceedings{kahatapitiya2025adacache,
  author = {Kahatapitiya, Kumara and Liu, Haozhe and He, Sen and Liu, Ding and Jia, Menglin and Zhang, Chenyang and Ryoo, Michael S. and Xie, Tian},
  title = {Adaptive Caching for Faster Video Generation with Diffusion Transformers},
  booktitle = {Proceedings of the IEEE/CVF International Conference on Computer Vision},
  pages = {15240--15252},
  month = oct,
  year = {2025}
}

@inproceedings{chu2025omnicache,
  author = {Chu, Huanpeng and Wu, Wei and Feng, Guanyu and Zhang, Yutao},
  title = {{OmniCache}: A Trajectory-Oriented Global Perspective on Training-Free Cache Reuse for Diffusion Transformer Models},
  booktitle = {Proceedings of the IEEE/CVF International Conference on Computer Vision},
  pages = {16302--16312},
  month = oct,
  year = {2025}
}

@article{saharia2022photorealistic,
  title={Photorealistic text-to-image diffusion models with deep language understanding},
  author={Saharia, Chitwan and Chan, William and Saxena, Saurabh and Li, Lala and Whang, Jay and Denton, Emily L and Ghasemipour, Kamyar and Gontijo Lopes, Raphael and Karagol Ayan, Burcu and Salimans, Tim and others},
  journal={Advances in neural information processing systems},
  volume={35},
  pages={36479--36494},
  year={2022}
}

@inproceedings{huang2024vbench,
  title={Vbench: Comprehensive benchmark suite for video generative models},
  author={Huang, Ziqi and He, Yinan and Yu, Jiashuo and Zhang, Fan and Si, Chenyang and Jiang, Yuming and Zhang, Yuanhan and Wu, Tianxing and Jin, Qingyang and Chanpaisit, Nattapol and others},
  booktitle={2024 IEEE/CVF Conference on Computer Vision and Pattern Recognition (CVPR)},
  pages={21807--21818},
  year={2024},
  organization={IEEE}
}

@inproceedings{li2023q,
  title={Q-diffusion: Quantizing diffusion models},
  author={Li, Xiuyu and Liu, Yijiang and Lian, Long and Yang, Huanrui and Dong, Zhen and Kang, Daniel and Zhang, Shanghang and Keutzer, Kurt},
  booktitle={2023 IEEE/CVF International Conference on Computer Vision (ICCV)},
  pages={17489--17499},
  year={2023},
  organization={IEEE}
}

@article{salimans2022progressive,
  title={Progressive distillation for fast sampling of diffusion models},
  author={Salimans, Tim and Ho, Jonathan},
  journal={arXiv preprint arXiv:2202.00512},
  year={2022}
}

@inproceedings{zheng2026forecast,
  title={Forecast then calibrate: Feature caching as ode for efficient diffusion transformers},
  author={Zheng, Shikang and Feng, Liang and Wang, Xinyu and Zhou, Qinming and Cai, Peiliang and Zou, Chang and Liu, Jiacheng and Lin, Yuqi and Chen, Junjie and Ma, Yue and others},
  booktitle={Proceedings of the AAAI Conference on Artificial Intelligence},
  volume={40},
  number={16},
  pages={13449--13457},
  year={2026}
}

@article{lu2025dpm,
  title={Dpm-solver++: Fast solver for guided sampling of diffusion probabilistic models},
  author={Lu, Cheng and Zhou, Yuhao and Bao, Fan and Chen, Jianfei and Li, Chongxuan and Zhu, Jun},
  journal={Machine Intelligence Research},
  volume={22},
  number={4},
  pages={730--751},
  year={2025},
  publisher={Springer}
}

@inproceedings{frans2025one,
  title={One step diffusion via shortcut models},
  author={Frans, Kevin and Hafner, Danijar and Levine, Sergey and Abbeel, Pieter},
  booktitle={International Conference on Learning Representations},
  volume={2025},
  pages={34668--34684},
  year={2025}
}

@inproceedings{chen2025q,
  title={Q-dit: Accurate post-training quantization for diffusion transformers},
  author={Chen, Lei and Meng, Yuan and Tang, Chen and Ma, Xinzhu and Jiang, Jingyan and Wang, Xin and Wang, Zhi and Zhu, Wenwu},
  booktitle={2025 IEEE/CVF Conference on Computer Vision and Pattern Recognition (CVPR)},
  pages={28306--28315},
  year={2025},
  organization={IEEE}
}

@inproceedings{zhao2023unipc,
  author = {Zhao, Wenliang and Bai, Lujia and Rao, Yongming and Zhou, Jie and Lu, Jiwen},
  title = {{UniPC}: A Unified Predictor-Corrector Framework for Fast Sampling of Diffusion Models},
  booktitle = {Advances in Neural Information Processing Systems},
  volume = {36},
  pages = {49842--49869},
  year = {2023}
}

@inproceedings{shang2023ptq4dm,
  author = {Shang, Yuzhang and Yuan, Zhihang and Xie, Bin and Wu, Bingzhe and Yan, Yan},
  title = {Post-Training Quantization on Diffusion Models},
  booktitle = {Proceedings of the IEEE/CVF Conference on Computer Vision and Pattern Recognition},
  pages = {1972--1981},
  month = jun,
  year = {2023}
}

@article{selvaraju2024fora,
  author = {Selvaraju, Pratheba and Ding, Tianyu and Chen, Tianyi and Zharkov, Ilya and Liang, Luming},
  title = {{FORA}: Fast-Forward Caching in Diffusion Transformer Acceleration},
  journal = {arXiv preprint arXiv:2407.01425},
  year = {2024}
}

@inproceedings{li2024fasterdiffusion,
  author = {Li, Senmao and Hu, Taihang and van de Weijer, Joost and Khan, Fahad Shahbaz and Liu, Tao and Li, Linxuan and Yang, Shiqi and Wang, Yaxing and Cheng, Ming-Ming and Yang, Jian},
  title = {Faster Diffusion: Rethinking the Role of the Encoder for Diffusion Model Inference},
  booktitle = {Advances in Neural Information Processing Systems},
  volume = {37},
  year = {2024}
}

@article{chen2024deltadit,
  author = {Chen, Pengtao and Shen, Mingzhu and Ye, Peng and Cao, Jianjian and Tu, Chongjun and Bouganis, Christos-Savvas and Zhao, Yiren and Chen, Tao},
  title = {{$\Delta$-DiT}: A Training-Free Acceleration Method Tailored for Diffusion Transformers},
  journal = {arXiv preprint arXiv:2406.01125},
  year = {2024}
}

@inproceedings{chen2026svdcache,
  author = {Chen, Guantao and Zheng, Shikang and Lin, Yuqi and Zhang, Linfeng},
  title = {Forecast the Principal, Stabilize the Residual: Subspace-Aware Feature Caching for Diffusion Transformers},
  booktitle = {Proceedings of the IEEE/CVF Conference on Computer Vision and Pattern Recognition},
  pages = {23632--23641},
  month = jun,
  year = {2026}
}
\bibliographystyle{iclr2027_conference}

\appendix
\clearpage

\begin{center}
    {\Large\bfseries Supplementary Material}
\end{center}

\section{Pseudocode}
\label{app:pseudocode}

\begingroup
\let\appendixalgorithm\algorithm
\renewcommand{\algorithm}[1][]{\appendixalgorithm[H]}
\begin{algorithm}[t]
\caption{RACE: Refresh-Anchored Cache}
\label{alg:race}
\small
\begin{algorithmic}[1]
\Require Velocity model $v_\theta$, time grid $0=t_0<\cdots<t_N=1$, cache scheduler $\mathcal{S}$
\Ensure Generated latent $x_N$
\State $x_0\sim\mathcal{N}(0,I)$; $\mathcal{H}\gets\emptyset$; $a\gets0$
\For{$i=0,\ldots,N-1$}
    \State $\Delta t_i\gets t_{i+1}-t_i$
    \If{$i\in\{0,N-1\}$ or $\mathcal{S}$ requests refresh at $(x_i,t_i)$}
        \State $v_i\gets v_\theta(x_i,t_i)$; $\widehat{C}_i\gets0$
        \If{$i>a+1$} \Comment{RAIC: correct the preceding reuse interval}
            \State $\widehat{v}_i\gets\Call{SGVE}{x_i,\mathcal{H}}$ \Comment{Use the previous predictor}
            \State $e_i\gets v_i-\widehat{v}_i$
            \State $\beta_j\gets(t_j-t_a)/(t_i-t_a)$ for $j=a,\ldots,i-1$
            \State $\widehat{C}_i\gets\left(\sum_{j=a}^{i-1}\Delta t_j\beta_j\right)e_i$
        \EndIf
        \State Append $(i,x_i,v_i)$ to $\mathcal{H}$, retaining the latest two observations
        \State $a\gets i$
        \State $x_{i+1}\gets x_i+\Delta t_i v_i+\widehat{C}_i$
    \Else
        \State $\widehat{v}_i\gets\Call{SGVE}{x_i,\mathcal{H}}$ \Comment{Predict the reuse velocity}
        \State $x_{i+1}\gets x_i+\Delta t_i\widehat{v}_i$
    \EndIf
\EndFor
\State \Return $x_N$
\Statex
\Function{SGVE}{$x_i,\mathcal{H}$} \Comment{State-Guided Velocity Extrapolation}
    \State Let $(b,x_b,v_b)$ be the latest observation in $\mathcal{H}$
    \If{$|\mathcal{H}|=1$}
        \State \Return $v_b$
    \EndIf
    \State Let $(a,x_a,v_a)$ be the preceding observation in $\mathcal{H}$
    \State $\Delta x_b\gets x_b-x_a$; $\Delta v_b\gets v_b-v_a$
    \State $\lambda_i\gets\langle\Delta x_b,x_i-x_b\rangle/\|\Delta x_b\|_2^2$ \Comment{Use $0$ if $\Delta x_b=0$}
    \State \Return $v_b+\lambda_i\Delta v_b$
\EndFunction
\end{algorithmic}
\end{algorithm}
\endgroup

\FloatBarrier

\section{Error Propagation in Residual Reuse}
\label{app:residual-reuse}

We follow the notation in the main text, with $x_i:=x_{t_i}$ and $v_i:=v_\theta(x_i,t_i)$; the indices $i,j,a,b$ denote discrete sampling steps.
We treat the state, hidden features, and velocity tensors of each sample as flattened vectors, and use $\|\cdot\|_2$ for the Euclidean norm.
The state updates and error integrals below use the discrete sampling process in Eq.~(\ref{eq:sampling-update}), with $\Delta t_i=t_{i+1}-t_i>0$.

For a fixed state $x_i$ and time condition $t_i$, the inputs to the output head under full computation and residual reuse are, respectively,
\begin{equation}
s_i=z_i+r_i,\qquad
\tilde s_i=z_i+r_b=s_i+\Delta s_i,\qquad
\Delta s_i=r_b-r_i.
\label{eq:app-head-inputs}
\end{equation}
The corresponding velocity difference is
\begin{equation}
\hat v_i^{\mathrm r}-v_i
=\mathcal P_i(s_i+\Delta s_i)-\mathcal P_i(s_i).
\label{eq:app-velocity-difference}
\end{equation}
If the output head $\mathcal P_i$ is continuously differentiable in a neighborhood of the line segment joining $s_i$ and $s_i+\Delta s_i$, the fundamental theorem of calculus gives
\begin{equation}
\begin{aligned}
\hat v_i^{\mathrm r}-v_i
&=J_{\mathcal P_i}(s_i)\Delta s_i+R_i,\\
R_i
&=\int_0^1
\left[J_{\mathcal P_i}(s_i+\tau\Delta s_i)
-J_{\mathcal P_i}(s_i)\right]\Delta s_i\,d\tau.
\end{aligned}
\label{eq:app-head-remainder}
\end{equation}
If the Jacobian also satisfies the Lipschitz condition
$\|J_{\mathcal P_i}(y)-J_{\mathcal P_i}(z)\|_{\mathrm{op}}\le L_i\|y-z\|_2$
in this neighborhood, where $\|\cdot\|_{\mathrm{op}}$ is the operator norm induced by the Euclidean norm, then
\begin{equation}
\begin{aligned}
\|R_i\|_2
&\le \int_0^1 L_i\tau\|\Delta s_i\|_2^2\,d\tau
=\frac{L_i}{2}\|\Delta s_i\|_2^2,\\
\|\hat v_i^{\mathrm r}-v_i\|_2
&\le \|J_{\mathcal P_i}(s_i)\Delta s_i\|_2
+\frac{L_i}{2}\|\Delta s_i\|_2^2.
\end{aligned}
\label{eq:app-head-error-bound}
\end{equation}
This bounds the remainder of the first-order approximation in Eq.~(\ref{eq:head-error}) under the stated assumptions.
The first-order velocity error is determined by $J_{\mathcal P_i}(s_i)\Delta s_i$: feature mismatch along high-gain directions can be amplified, and output normalization does not guarantee its removal.
Starting from the same state, one Euler update with the two velocities produces a state difference of $\Delta t_i(\hat v_i^{\mathrm r}-v_i)$, which changes subsequent network inputs.

\paragraph{Relation to the training feature distribution.}
During standard training, the output head receives hidden features computed by the full network from training inputs and their timestep conditioning.
Residual reuse combines the current input features $z_i$ with a previous residual $r_b$, potentially changing the feature distribution presented to the head at a given timestep.
The training objective does not explicitly require reused features and their full-computation counterparts to yield the same velocity, so it provides no guarantee that the head eliminates the velocity error introduced by reuse.

\section{Comparison with Time-guided Extrapolation}
\label{app:taylorseer-comparison}

\begin{figure}[H]
    \centering
    \includegraphics[width=\linewidth]{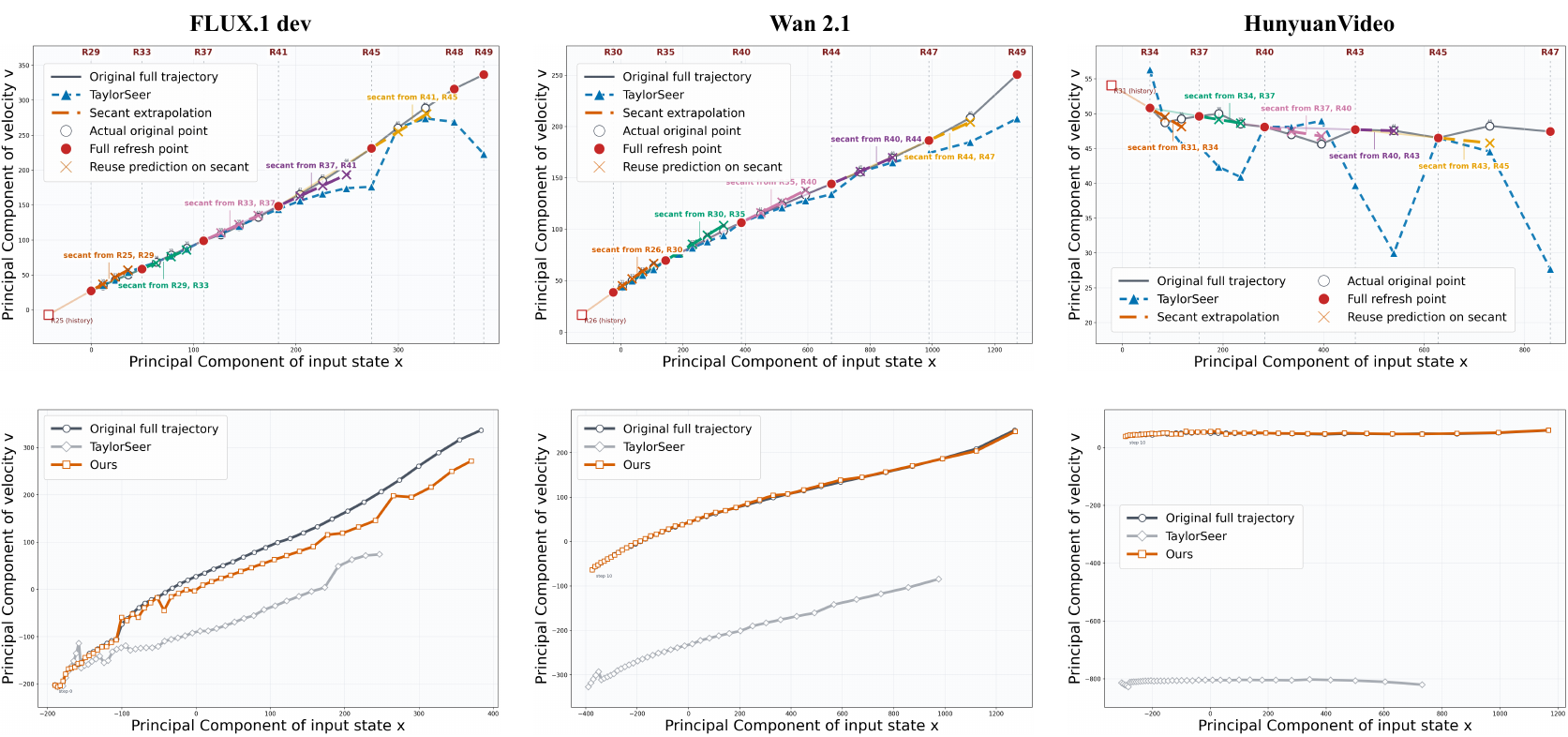}
    \caption{Comparison with TaylorSeer in PCA-projected state--velocity space on FLUX.1-dev, Wan2.1, and HunyuanVideo. Top: velocity predictions from TaylorSeer and SGVE relative to full computation. Bottom: sampling trajectories of full computation, TaylorSeer, and RACE.}
    \label{fig:taylorseer-comparison}
\end{figure}

TaylorSeer~\citep{liu2025taylorseer} extrapolates cached features using a Taylor expansion in the sampling-step interval since the latest refresh.
SGVE extrapolates the final velocity with a coefficient determined by the current state displacement (Eq.~(\ref{eq:state-projection})), allowing its extrapolation scale to vary across samples even under identical sampling and refresh grids.
In the top row of Fig.~\ref{fig:taylorseer-comparison}, SGVE follows the local full-computation trend more closely in the displayed intervals, while TaylorSeer shows larger deviations, particularly on HunyuanVideo.

In the bottom row, RACE remains closer to the full-computation reference, with particularly close alignment on Wan2.1 and HunyuanVideo.
The FLUX.1-dev example still shows a visible gap, indicating that RACE reduces rather than eliminates trajectory deviations.
The quantitative comparison of velocity approximation rules on FLUX.1-dev is reported in Tab.~\ref{tab:ablation-prediction}.

\section{More Ablation}
\label{app:multi-point-extrapolation}

We evaluate all variants on the 200 DrawBench prompts with FLUX.1-dev, using 50 sampling steps, $1024\times1024$ resolution, BF16 precision, and matching random seeds across variants.
With the SeaCache threshold set to $0.225$, we replace only SGVE's two-point secant with a quadratic least-squares fit to the latest 4, 6, or 8 refresh observations, constrained to pass through the latest observation.
All other components, including RAIC, remain unchanged.

\begin{table}[H]
    \centering
    \setlength{\belowcaptionskip}{7pt}
    \caption{State-guided multi-point extrapolation on FLUX.1-dev and DrawBench. }
    \label{tab:multi-point-extrapolation}
    \setlength{\tabcolsep}{8pt}
    \begin{tabular}{lrrrr}
        \toprule
        \# Refresh points & Latency (s) $\downarrow$ & PSNR $\uparrow$ & LPIPS $\downarrow$ & SSIM $\uparrow$ \\
        \midrule
        2 (SGVE) & \textbf{4.145} & \textbf{32.962} & \textbf{0.02890} & \textbf{0.96226} \\
        4 & 4.155 & 32.220 & 0.03323 & 0.95737 \\
        6 & 4.154 & 31.892 & 0.03420 & 0.95676 \\
        8 & 4.157 & 31.548 & 0.03581 & 0.95515 \\
        \bottomrule
    \end{tabular}
\end{table}

In Tab.~\ref{tab:multi-point-extrapolation}, the 4-, 6-, and 8-point variants reduce PSNR by $0.742$, $1.070$, and $1.414$\,dB, respectively, relative to two-point SGVE, with higher LPIPS and lower SSIM.
Latency remains nearly unchanged at $4.145$--$4.157$\,s.
Among these variants, more refresh points degrade all three fidelity metrics.

We explain that more observations span a longer history, over which the local state--velocity relationship can change.
Fitting older observations may compromise the slope and curvature estimates near the current state, even when the curve passes through the latest observation.
The resulting extrapolation errors affect subsequent sampler states, and endpoint correction does not guarantee recovery of the full-computation trajectory.
These results favor the two-point secant for more accurate velocity extrapolation.

\section{Visualization of More Principal Components}
\label{app:additional-components}

\begin{figure}[H]
    \centering
    \includegraphics[width=\linewidth]{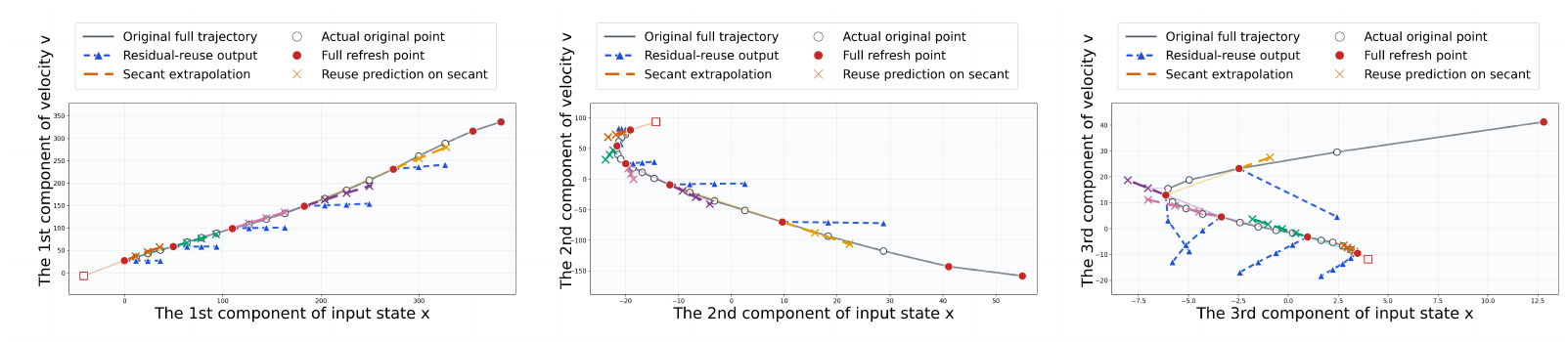}
    \caption{State--velocity relationships in the first (left), second (middle), and third (right) principal components, following the same comparison protocol used in the top row of Fig.~\ref{fig:state-velocity}.}
    \label{fig:additional-components}
\end{figure}

PCA is fitted separately to states and velocities from the full-computation run.
Residual-reuse outputs are evaluated at the refresh endpoints without changing the sampling trajectory.
The second and third components reveal more curved state--velocity relationships than the first.
Secant extrapolation generally remains close to the original full trajectory, whereas residual reuse shows larger deviations, particularly in the third component.
These additional projections provide qualitative evidence that the observed local linearity extends beyond the first principal component.

\section{Secant Form of SGVE}
\label{app:secant}

Let $\Delta x_b=x_b-x_a$ and $\Delta v_b=v_b-v_a$.
For $\Delta x_b\ne0$, differentiating the least-squares objective in Eq.~(\ref{eq:state-projection}) gives
\begin{equation}
\frac{d}{d\lambda}
\left\|(x_i-x_b)-\lambda\Delta x_b\right\|_2^2
=-2\langle\Delta x_b,x_i-x_b\rangle
+2\lambda\|\Delta x_b\|_2^2.
\label{eq:app-projection-derivative}
\end{equation}
Setting the derivative to zero yields the unique least-squares solution
\begin{equation}
\lambda_i
=\frac{\langle\Delta x_b,x_i-x_b\rangle}{\|\Delta x_b\|_2^2}.
\label{eq:app-projection-solution}
\end{equation}
Substituting this coefficient into Eq.~(\ref{eq:velocity-extrapolation}) and writing the inner product as a matrix product gives
\begin{equation}
\begin{aligned}
\hat v_i-v_b
&=\Delta v_b\,
\frac{\Delta x_b^\top(x_i-x_b)}{\|\Delta x_b\|_2^2}\\
&=\left(\frac{\Delta v_b\Delta x_b^\top}{\|\Delta x_b\|_2^2}\right)(x_i-x_b).
\end{aligned}
\label{eq:app-secant-derivation}
\end{equation}
Thus, for fixed refresh points $a,b$, the predicted velocity increment is a linear map of the current state displacement.
Writing its matrix as $B_b$, we obtain
\begin{equation}
B_b:=\frac{\Delta v_b\Delta x_b^\top}{\|\Delta x_b\|_2^2},\qquad
\hat v_i=v_b+B_b(x_i-x_b).
\label{eq:app-secant-matrix}
\end{equation}
This is an equivalent matrix form of the existing extrapolation rule and requires no additional fitting.
For $D$-dimensional states and velocities, $\Delta v_b\Delta x_b^\top$ is a $D\times D$ outer-product matrix.
Each column is a multiple of $\Delta v_b$, so its column space has dimension at most one.
Equivalently, for any state displacement $h$,
\begin{equation}
B_bh=\frac{\Delta x_b^\top h}{\|\Delta x_b\|_2^2}\,\Delta v_b
\in\operatorname{span}\{\Delta v_b\},
\qquad \operatorname{rank}(B_b)\le1.
\label{eq:app-secant-rank}
\end{equation}
The map also satisfies the secant condition
\begin{equation}
B_b\Delta x_b
=\frac{\Delta v_b\,\Delta x_b^\top\Delta x_b}{\|\Delta x_b\|_2^2}
=\Delta v_b,
\label{eq:app-secant-condition}
\end{equation}
mapping the previous state increment exactly to the corresponding velocity increment.
Given $\Delta x_b\ne0$, $B_b$ has rank one if $\Delta v_b\ne0$, and is the zero matrix with rank zero if $\Delta v_b=0$.

The predictor therefore uses only the projection of the current displacement onto the previous direction $\Delta x_b$ and converts it into a velocity increment along $\Delta v_b$.
Displacements orthogonal to $\Delta x_b$ are mapped to zero.
The implementation requires only inner products and vector operations, without explicitly constructing $B_b$.
If $\Delta x_b=0$, the closed-form solution is undefined and the least-squares objective is independent of $\lambda$; setting $\lambda_i=0$ recovers $\hat v_i=v_b$.
When only one previous refresh point is available, we use its velocity directly, as described in Sec.~\ref{sec:extrapolation}.

\section{Error Analysis of RAIC}
\label{app:raic-error}

By the triangle inequality, Eqs.~(\ref{eq:exact-correction}) and~(\ref{eq:estimated-correction}) give a bound that requires no smoothness of the interval errors:
\begin{equation}
\begin{aligned}
C_b-\hat C_b
&=\sum_{j=a}^{b-1}\Delta t_j(e_j-\beta_j e_b),\\
\|C_b-\hat C_b\|_2
&\le\sum_{j=a}^{b-1}\Delta t_j\|e_j-\beta_j e_b\|_2.
\end{aligned}
\label{eq:app-raic-general-bound}
\end{equation}
Thus, correction accuracy depends on the weighted error of the linear endpoint model within the interval.

Let $T_{ab}=t_b-t_a$.
Assume that the errors of the same previous predictor admit a twice continuously differentiable representation $e(t)$ on $[t_a,t_b]$, with $e(t_j)=e_j$ and $\|e''(t)\|_2\le M$.
The linear interpolation is $\ell(t)=(t-t_a)e_b/T_{ab}$.
Applying the scalar linear interpolation remainder bound to $\langle d,e(t)\rangle$ for any unit vector $d$ gives
\begin{equation}
|\langle d,e(t)-\ell(t)\rangle|
\le\frac{M}{2}(t-t_a)(t_b-t).
\label{eq:app-interpolation-remainder}
\end{equation}
Taking the supremum over all unit vectors and substituting into Eq.~(\ref{eq:app-raic-general-bound}) gives
\begin{equation}
\begin{aligned}
\|C_b-\hat C_b\|_2
&\le\frac{M}{2}
\sum_{j=a}^{b-1}\Delta t_j(t_j-t_a)(t_b-t_j)\\
&\le\frac{M T_{ab}^3}{8}.
\end{aligned}
\label{eq:app-raic-smooth-bound}
\end{equation}
The last step follows from $(t_j-t_a)(t_b-t_j)\le T_{ab}^2/4$ and $\sum_{j=a}^{b-1}\Delta t_j=T_{ab}$, and also holds on nonuniform increasing time grids.
If the error is affine in time, $e_j=\beta_j e_b$ and $C_b=\hat C_b$.
Twice continuous differentiability is an additional assumption; discrete sampling does not guarantee it.

\section{Online Accumulation of RAIC}
\label{app:raic-online}

Starting at refresh step $a$, maintain the running sums
\begin{equation}
S_0=\sum_{j=a}^{b-1}\Delta t_j,\qquad
S_1=\sum_{j=a}^{b-1}\Delta t_j t_j.
\label{eq:app-raic-accumulators}
\end{equation}
When the scheduler selects refresh at step $b$, compute
\begin{equation}
w_b=\frac{S_1-t_aS_0}{t_b-t_a}
=\sum_{j=a}^{b-1}\Delta t_j\beta_j,\qquad
\hat C_b=w_be_b.
\label{eq:app-raic-online-weight}
\end{equation}
This requires two scalar accumulators and no storage of intermediate velocity error tensors.
If $b=a+1$, there are no reuse steps, so $w_b=0$ and no correction is needed.

To avoid zeroing the endpoint error or counting a step twice, process refresh step $b$ in the following order:
\begin{enumerate}
    \item Retain the previous predictor and evaluate $\hat v_b$ and $v_b=v_\theta(x_b,t_b)$ at the same state $x_b$ before correction, obtaining $e_b=v_b-\hat v_b$.
    \item Compute $w_b$ and $\hat C_b$ from accumulators covering only steps $a,\ldots,b-1$.
    \item Store the original observation $(x_b,v_b)$, update the predictor from the latest two refresh points, and apply $x_{b+1}=x_b+\Delta t_bv_b+\hat C_b$.
    Do not pair corrected states with old velocities or replace cached $v_b$ with an effective velocity that includes the displacement correction.
    \item Reset the accumulators for the new interval starting at $b$, then add $\Delta t_b$ and $\Delta t_b t_b$ to the new $S_0$ and $S_1$, respectively.
    At subsequent reuse steps, accumulate these quantities after each state update.
\end{enumerate}
Apply the correction once to the refresh-step update, without replaying earlier sampling steps.
If no refresh follows the final reuse interval, its endpoint error is unobserved and no endpoint correction is applied.

\section{Construction Details for Figures~\ref{fig:state-velocity} and~\ref{fig:error-structure}}
\label{app:figure-construction}

\paragraph{Construction of Figure~\ref{fig:state-velocity}.}
For each model, we record the input state $x_i$ and output velocity $v_i$ at all 50 sampling steps.
FLUX.1-dev uses DrawBench and both video models use VBench.
We fit one-dimensional PCA separately to the flattened states and velocities of the full-computation run.
All curves for that model use these same fixed means and principal directions, with state on the horizontal axis and velocity on the vertical axis.

\emph{Top row: same-state comparison.}
Sampling always uses full-computation velocities.
SeaCache's gate determines refresh steps on this original trajectory, while its residual-reuse outputs are recorded at the same states without affecting sampling.
For each reuse step $i$, the two preceding refreshes $a<b<i$ define the SGVE coefficient $\lambda_i$ in the original high-dimensional state space.
We plot the projections of
$$
    \widehat{x}_i=x_b+\lambda_i(x_b-x_a),
    \qquad
    \widehat{v}_i=v_b+\lambda_i(v_b-v_a).
$$
Thus, prediction crosses lie on the projected historical secant by construction; open circles show the actual $(x_i,v_i)$, and triangles show SeaCache outputs at $x_i$.
Red points and vertical dashed lines mark refreshes.
The displayed windows are steps 33--48, 30--47, and 34--45 for FLUX, Wan, and HunyuanVideo, respectively, with one preceding refresh retained to define the first secant.

\emph{Bottom row: independent sampling trajectories.}
Full computation, SeaCache, and RACE start from identical noise and conditioning within each model, but each method feeds its own outputs back into sampling.
We project the recorded states and sampler-facing velocities onto the same PCA axes.
FLUX is shown from step~0, and both video models from step~10.

\paragraph{Construction of Figure~\ref{fig:error-structure}.}
We run FLUX.1-dev on all 200 DrawBench prompts using 50 Euler steps, $1024\times1024$ resolution, guidance~3.5, and SeaCache threshold~0.3.
Reuse steps use SGVE, with RAIC disabled.
At each reuse state, an additional full evaluation measures $e_j=v_\theta(x_j,t_j)-\widehat{v}_j$ without changing the cache or sampling trajectory.
At the next refresh $b$, we compute $e_b$ using the previous predictor, before updating its history.
All measurements use full-dimensional tensors, not PCA, and cover 5,830 reuse points in 2,606 intervals.

In (a), each point plots $q_j=\langle e_j,e_b\rangle/\|e_b\|_2^2$ against $\beta_j=(t_j-t_a)/(t_b-t_a)$; in (b), it plots $\cos(e_j,e_b)$ against $\beta_j$.
Green curves are step-size-weighted means in 16 equal-width $\beta$ bins; red dashed lines indicate $q_j=\beta_j$ and cosine~1.
The endpoints $(0,0)$ and $(1,1)$ in (a) are boundary constraints, not additional observations.

In (c), we compare three error estimates at reuse steps: $\widetilde e_j=0$, $e_b$, and $\beta_j e_b$.
The point-error bars report $\sum |\Delta t_j|\|e_j-\widetilde e_j\|_2^2 /\sum |\Delta t_j|\|e_j\|_2^2$, pooled over all reuse points.
For each interval $(a,b)$, we also form
\[
    C_{a,b}=\sum_{j=a+1}^{b-1}\Delta t_j e_j,
    \qquad
    \widetilde C_{a,b}=\sum_{j=a+1}^{b-1}\Delta t_j\widetilde e_j.
\]
The interval-error bars report $\sum_{(a,b)}\|C_{a,b}-\widetilde C_{a,b}\|_2^2 /\sum_{(a,b)}\|C_{a,b}\|_2^2$.
Both ratios sum errors before normalization, rather than averaging per-prompt ratios.
In the order above, point errors are $1.00/2.24/0.28$, and interval errors are $1.00/2.65/0.31$.

\section{Comparison with ERTACache and FoCa}
\label{app:ertacache_foca}

\paragraph{ERTACache.}
ERTACache~\citep{peng2026ertacache} explicitly addresses cache-error accumulation through an offline-selected reuse schedule, integration-step adjustment, and cached-output rectification. 
Its error model uses coefficients precomputed from calibration data through residual linearization and applies the estimated correction during sampling.

\paragraph{FoCa.}
FoCa~\citep{zheng2026forecast} models hidden-feature evolution as a feature ODE. It combines BDF2-inspired forecasting from recent features and feature-derivative estimates with Heun-style calibration anchored to
the latest fully computed feature. 
This calibration refines the predicted hidden feature at reuse steps to reduce overshoot.

\paragraph{RACE.}
SGVE instead extrapolates the final velocity using the current latent state displacement and two online state--velocity observations. 
RAIC uses a newly observed refresh-endpoint velocity residual to estimate the time-weighted error accumulated over the preceding reuse interval and adds this estimate directly to the latent state. 
Thus, its correction is neither offline-calibrated output rectification nor reuse-step feature
calibration. 
Neither SGVE nor RAIC requires offline error fitting or changes the sampling-time grid. 
Our contribution is this coupling of state-guided velocity prediction and refresh-anchored integral correction, not the general idea of cache-error correction or predictor--corrector design.

\paragraph{Comparison Experiment.}
Table~\ref{tab:ertacache_wan} compares ERTACache and RACE on Wan 2.1 1.3B.
At the same 4,769 TFLOPs, RACE improves PSNR by 5.72\,dB and reduces LPIPS from 0.069 to 0.022, with 0.2\,s higher latency. 
We do not report FoCa results because its code was not publicly available at the time of our
experiments.

\begin{table}[t]
    \centering
    \small
    \caption{Comparison on Wan 2.1 1.3B at matched computational cost.}
    \label{tab:ertacache_wan}
    \begin{tabular}{lrrrrrr}
        \toprule
        Method & Param. & Latency (s) $\downarrow$ & TFLOPs $\downarrow$
               & PSNR $\uparrow$ & LPIPS $\downarrow$ & SSIM $\uparrow$ \\
        \midrule
        ERTACache & $\lambda=0.08$ & \textbf{27.1} & 4769 & 25.43 & 0.069 & 0.885 \\
        RACE      & $\delta=0.20$ & 27.3 & 4769 & \textbf{31.15}
                  & \textbf{0.022} & \textbf{0.951} \\
        \bottomrule
    \end{tabular}
\end{table}

\section{Complete Quantitative Results}
\label{app:complete-results}
Tables~\ref{tab:wan-full}--\ref{tab:h3-full} report the complete results for each model.
Latency speedup is the Original latency divided by the latency of the current method; FLOPs speedup is defined analogously.
Both ratios are computed from the displayed values and rounded to two decimal places.
Parameters, latency, TFLOPs, PSNR, LPIPS, and SSIM match the corresponding main-text tables.

\begin{table}[H]
\centering
\caption{Complete quantitative results on Wan 2.1 1.3B. Speedups are relative to the Original row.}
\label{tab:wan-full}
\begingroup
\setlength{\tabcolsep}{2pt}
\setlength{\abovecaptionskip}{4pt}
\setlength{\belowcaptionskip}{6pt}
\renewcommand{\arraystretch}{1.16}
\fontsize{8pt}{9.4pt}\selectfont
\def\completeresultrows{%
\toprule
Method & Param. & \shortstack{Latency\\(s)$\downarrow$} & \shortstack{Latency\\speedup$\uparrow$} & TFLOPs$\downarrow$ & \shortstack{FLOPs\\speedup$\uparrow$} & PSNR$\uparrow$ & LPIPS$\downarrow$ & SSIM$\uparrow$ \\
\midrule
Original & --- & 54.5 & 1.00$\times$ & 9934 & 1.00$\times$ & --- & --- & --- \\
25 steps & --- & 27.8 & 1.96$\times$ & 4967 & 2.00$\times$ & 14.78 & 0.379 & 0.583 \\
15 steps & --- & 17.2 & 3.17$\times$ & 2980 & 3.33$\times$ & 13.28 & 0.476 & 0.511 \\
\midrule
TeaCache & $\delta\! =\! 0.09$ & 31.5 & 1.73$\times$ & 4967 & 2.00$\times$ & 23.53 & 0.112 & 0.839 \\
TaylorSeer & $\mathcal{S}=2$ & 32.6 & 1.67$\times$ & 5166 & 1.92$\times$ & 18.38 & 0.241 & 0.712 \\
SenCache & $\varepsilon\! =\! 0.01$ & 31.7 & 1.72$\times$ & 4959 & 2.00$\times$ & 29.62 & 0.048 & 0.936 \\
DiCache & $\delta\! =\! 0.10$ & 28.2 & 1.93$\times$ & 4808 & 2.07$\times$ & 27.23 & 0.056 & 0.905 \\
SeaCache & $\delta\! =\! 0.20$ & \textbf{27.2} & 2.00$\times$ & \textbf{4769} & 2.08$\times$ & 29.38 & 0.043 & 0.931 \\
\rowcolor[HTML]{EDF2F7}
\textbf{RACE} & $\delta\! =\! 0.20$ & 27.3 & 2.00$\times$ & \textbf{4769} & 2.08$\times$ & \textbf{31.15} & \textbf{0.022} & \textbf{0.951} \\
\midrule
TeaCache & $\delta\! =\! 0.20$ & 22.0 & 2.48$\times$ & 3581 & 2.77$\times$ & 19.16 & 0.244 & 0.720 \\
TaylorSeer & $\mathcal{S}=4$ & 21.8 & 2.50$\times$ & 3580 & 2.77$\times$ & 14.20 & 0.440 & 0.561 \\
SenCache & $\varepsilon\! =\! 0.10$ & 23.7 & 2.30$\times$ & \textbf{3167} & 3.14$\times$ & 21.66 & 0.194 & 0.782 \\
DiCache & $\delta\! =\! 0.20$ & 23.0 & 2.37$\times$ & 3203 & 3.10$\times$ & 23.63 & 0.101 & 0.846 \\
SeaCache & $\delta\! =\! 0.35$ & \textbf{19.8} & 2.75$\times$ & 3378 & 2.94$\times$ & 23.53 & 0.119 & 0.828 \\
\rowcolor[HTML]{EDF2F7}
\textbf{RACE} & $\delta\! =\! 0.35$ & \textbf{19.8} & 2.75$\times$ & 3378 & 2.94$\times$ & \textbf{24.40} & \textbf{0.088} & \textbf{0.854} \\
\bottomrule
}
\setbox0=\hbox{\begin{tabular}{@{}l*{8}{c}@{}}\completeresultrows\end{tabular}}
\dimen0=\dimexpr\linewidth-\wd0\relax
\divide\dimen0 by 16
\advance\tabcolsep by \dimen0
\begin{tabular}{@{}l*{8}{c}@{}}
\completeresultrows
\end{tabular}
\endgroup
\end{table}

\begin{table}[H]
\centering
\caption{Complete quantitative results on HunyuanVideo. Speedups are relative to the Original row.}
\label{tab:hunyuan-full}
\begingroup
\setlength{\tabcolsep}{2pt}
\setlength{\abovecaptionskip}{4pt}
\setlength{\belowcaptionskip}{6pt}
\renewcommand{\arraystretch}{1.16}
\fontsize{8pt}{9.4pt}\selectfont
\def\completeresultrows{%
\toprule
Method & Param. & \shortstack{Latency\\(s)$\downarrow$} & \shortstack{Latency\\speedup$\uparrow$} & TFLOPs$\downarrow$ & \shortstack{FLOPs\\speedup$\uparrow$} & PSNR$\uparrow$ & LPIPS$\downarrow$ & SSIM$\uparrow$ \\
\midrule
Original & --- & 78.9 & 1.00$\times$ & 14703 & 1.00$\times$ & --- & --- & --- \\
25 steps & --- & 42.1 & 1.87$\times$ & 7351 & 2.00$\times$ & 20.12 & 0.255 & 0.717 \\
15 steps & --- & 27.4 & 2.88$\times$ & 4411 & 3.33$\times$ & 17.25 & 0.375 & 0.633 \\
\midrule
TeaCache & $\delta\! =\! 0.12$ & 43.1 & 1.83$\times$ & 7317 & 2.01$\times$ & 23.55 & 0.166 & 0.808 \\
TaylorSeer & $\mathcal{S}=2$ & 46.9 & 1.68$\times$ & 7645 & 1.92$\times$ & 24.93 & 0.137 & 0.836 \\
SenCache & $\varepsilon\! =\! 0.28$ & 41.0 & 1.92$\times$ & 7272 & 2.02$\times$ & 30.19 & 0.067 & 0.907 \\
DiCache & $\delta\! =\! 0.065$ & 40.8 & 1.93$\times$ & 7221 & 2.04$\times$ & 32.40 & 0.047 & 0.930 \\
SeaCache & $\delta\! =\! 0.26$ & 40.9 & 1.93$\times$ & 7060 & 2.08$\times$ & 32.44 & 0.048 & 0.930 \\
\rowcolor[HTML]{EDF2F7}
\textbf{RACE} & $\delta\! =\! 0.26$ & \textbf{40.7} & 1.94$\times$ & \textbf{7060} & 2.08$\times$ & \textbf{35.71} & \textbf{0.027} & \textbf{0.952} \\
\midrule
TeaCache & $\delta\! =\! 0.24$ & 27.7 & 2.85$\times$ & 4422 & 3.32$\times$ & 20.17 & 0.267 & 0.722 \\
TaylorSeer & $\mathcal{S}=4$ & 29.0 & 2.72$\times$ & \textbf{4413} & 3.33$\times$ & 20.75 & 0.232 & 0.737 \\
SenCache & $\varepsilon\! =\! 0.60$ & 27.0 & 2.92$\times$ & 4530 & 3.25$\times$ & 24.30 & 0.162 & 0.816 \\
DiCache & $\delta\! =\! 0.31$ & 26.6 & 2.97$\times$ & 4495 & 3.27$\times$ & 25.71 & 0.144 & 0.842 \\
SeaCache & $\delta\! =\! 0.50$ & \textbf{26.4} & 2.99$\times$ & 4452 & 3.30$\times$ & 24.79 & 0.151 & 0.827 \\
\rowcolor[HTML]{EDF2F7}
\textbf{RACE} & $\delta\! =\! 0.50$ & \textbf{26.4} & 2.99$\times$ & 4454 & 3.30$\times$ & \textbf{26.98} & \textbf{0.108} & \textbf{0.864} \\
\bottomrule
}
\setbox0=\hbox{\begin{tabular}{@{}l*{8}{c}@{}}\completeresultrows\end{tabular}}
\dimen0=\dimexpr\linewidth-\wd0\relax
\divide\dimen0 by 16
\advance\tabcolsep by \dimen0
\begin{tabular}{@{}l*{8}{c}@{}}
\completeresultrows
\end{tabular}
\endgroup
\end{table}

\begin{table}[H]
\centering
\caption{Complete quantitative results on FLUX.1-dev. Speedups are relative to the Original row.}
\label{tab:flux-full}
\begingroup
\setlength{\tabcolsep}{2pt}
\setlength{\abovecaptionskip}{4pt}
\setlength{\belowcaptionskip}{6pt}
\renewcommand{\arraystretch}{1.16}
\fontsize{8pt}{9.4pt}\selectfont
\def\completeresultrows{%
\toprule
Method & \shortstack{Latency\\(s)$\downarrow$} & \shortstack{Latency\\speedup$\uparrow$} & TFLOPs$\downarrow$ & \shortstack{FLOPs\\speedup$\uparrow$} & PSNR$\uparrow$ & LPIPS$\downarrow$ & SSIM$\uparrow$ \\
\midrule
Original & 7.8 & 1.00$\times$ & 1861 & 1.00$\times$ & --- & --- & --- \\
25 steps & 3.9 & 2.00$\times$ & 930 & 2.00$\times$ & 17.54 & 0.302 & 0.740 \\
15 steps & 2.4 & 3.25$\times$ & 558 & 3.34$\times$ & 15.36 & 0.414 & 0.663 \\
\midrule
TeaCache ($\delta=0.3$) & 4.2 & 1.86$\times$ & 969 & 1.92$\times$ & 21.18 & 0.184 & 0.819 \\
TaylorSeer ($\mathcal{S}=3$) & 3.7 & 2.11$\times$ & 831 & 2.24$\times$ & 24.65 & 0.126 & 0.875 \\
SenCache ($\varepsilon=0.26$) & 3.8 & 2.05$\times$ & 807 & 2.31$\times$ & 27.49 & 0.079 & 0.913 \\
DiCache ($\delta=0.1$) & 3.8 & 2.05$\times$ & 866 & 2.15$\times$ & 27.62 & 0.059 & 0.932 \\
SeaCache ($\delta=0.3$) & \textbf{3.6} & 2.17$\times$ & \textbf{777} & 2.40$\times$ & 27.03 & 0.086 & 0.906 \\
\rowcolor[HTML]{EDF2F7}
\textbf{RACE} ($\delta=0.3$) & \textbf{3.6} & 2.17$\times$ & \textbf{777} & 2.40$\times$ & \textbf{30.26} & \textbf{0.051} & \textbf{0.938} \\
\midrule
TeaCache ($\delta=0.6$) & 2.5 & 3.12$\times$ & 559 & 3.33$\times$ & 17.24 & 0.339 & 0.701 \\
TaylorSeer ($\mathcal{S}=5$) & 2.7 & 2.89$\times$ & 521 & 3.57$\times$ & 19.85 & 0.222 & 0.777 \\
SenCache ($\varepsilon=0.88$) & 2.5 & 3.12$\times$ & 570 & 3.26$\times$ & 19.53 & 0.251 & 0.766 \\
DiCache ($\delta=0.4$) & 2.5 & 3.12$\times$ & 572 & 3.25$\times$ & 21.58 & 0.167 & 0.827 \\
SeaCache ($\delta=0.6$) & \textbf{2.4} & 3.25$\times$ & \textbf{484} & 3.85$\times$ & 21.26 & 0.213 & 0.807 \\
\rowcolor[HTML]{EDF2F7}
\textbf{RACE} ($\delta=0.6$) & \textbf{2.4} & 3.25$\times$ & \textbf{484} & 3.85$\times$ & \textbf{22.92} & \textbf{0.150} & \textbf{0.848} \\
\bottomrule
}
\setbox0=\hbox{\begin{tabular}{@{}l*{7}{c}@{}}\completeresultrows\end{tabular}}
\dimen0=\dimexpr\linewidth-\wd0\relax
\divide\dimen0 by 14
\advance\tabcolsep by \dimen0
\begin{tabular}{@{}l*{7}{c}@{}}
\completeresultrows
\end{tabular}
\endgroup
\end{table}

\begin{table}[H]
\centering
\caption{Complete quantitative results on MiniMax-H3. Speedups are relative to the Original row.}
\label{tab:h3-full}
\begingroup
\setlength{\tabcolsep}{2pt}
\setlength{\abovecaptionskip}{4pt}
\setlength{\belowcaptionskip}{6pt}
\renewcommand{\arraystretch}{1.16}
\fontsize{8pt}{9.4pt}\selectfont
\def\completeresultrows{%
\toprule
Method & \shortstack{Latency\\(s)$\downarrow$} & \shortstack{Latency\\speedup$\uparrow$} & TFLOPs$\downarrow$ & \shortstack{FLOPs\\speedup$\uparrow$} & PSNR$\uparrow$ & LPIPS$\downarrow$ & SSIM$\uparrow$ \\
\midrule
Original & 132.5 & 1.00$\times$ & 31294 & 1.00$\times$ & --- & --- & --- \\
25 steps & 81.0 & 1.64$\times$ & 16215 & 1.93$\times$ & 17.78 & 0.340 & 0.643 \\
15 steps & 61.3 & 2.16$\times$ & 9925 & 3.15$\times$ & 15.7 & 0.435 & 0.583 \\
\midrule
TeaCache ($\delta=0.23$) & 68.9 & 1.92$\times$ & 15123 & 2.07$\times$ & 18.66 & 0.302 & 0.667 \\
TaylorSeer ($\mathcal{S}=2$) & \textbf{73.3} & 1.81$\times$ & 16966 & 1.84$\times$ & 18.90 & 0.291 & 0.650 \\
SenCache ($\varepsilon=0.37$) & 74.6 & 1.78$\times$ & 15436 & 2.03$\times$ & 23.47 & 0.157 & 0.808 \\
DiCache ($\delta=0.07$) & 74.4 & 1.78$\times$ & 15484 & 2.02$\times$ & 22.28 & 0.190 & 0.761 \\
SeaCache ($\delta=0.28$) & 74.9 & 1.77$\times$ & 15584 & 2.01$\times$ & 23.34 & 0.173 & 0.782 \\
\rowcolor[HTML]{EDF2F7}
\textbf{RACE} ($\delta=0.28$) & 73.4 & 1.81$\times$ & \textbf{15329} & 2.04$\times$ & \textbf{25.16} & \textbf{0.129} & \textbf{0.820} \\
\midrule
TeaCache ($\delta=0.42$) & 56.2 & 2.36$\times$ & 10177 & 3.07$\times$ & 17.34 & 0.357 & 0.630 \\
TaylorSeer ($\mathcal{S}=4$) & 56.1 & 2.36$\times$ & 10177 & 3.07$\times$ & 13.95 & 0.584 & 0.509 \\
SenCache ($\varepsilon=2.20$) & 55.9 & 2.37$\times$ & 10176 & 3.08$\times$ & 17.74 & 0.336 & 0.640 \\
DiCache ($\delta=0.31$) & 53.2 & 2.49$\times$ & \textbf{8942} & 3.50$\times$ & 17.87 & 0.314 & 0.655 \\
SeaCache ($\delta=0.55$) & 53.1 & 2.50$\times$ & 9392 & 3.33$\times$ & 17.69 & 0.348 & 0.642 \\
\rowcolor[HTML]{EDF2F7}
\textbf{RACE} ($\delta=0.55$) & \textbf{52.1} & 2.54$\times$ & 9281 & 3.37$\times$ & \textbf{19.72} & \textbf{0.254} & \textbf{0.695} \\
\bottomrule
}
\setbox0=\hbox{\begin{tabular}{@{}l*{7}{c}@{}}\completeresultrows\end{tabular}}
\dimen0=\dimexpr\linewidth-\wd0\relax
\divide\dimen0 by 14
\advance\tabcolsep by \dimen0
\begin{tabular}{@{}l*{7}{c}@{}}
\completeresultrows
\end{tabular}
\endgroup
\end{table}

\section{Additional Diagnostic Visualizations}
\label{app:additional_diagnostics}
\subsection{Endpoint-Error Diagnostics on HunyuanVideo}

\begin{figure*}[t]
    \centering
    \includegraphics[width=\textwidth]{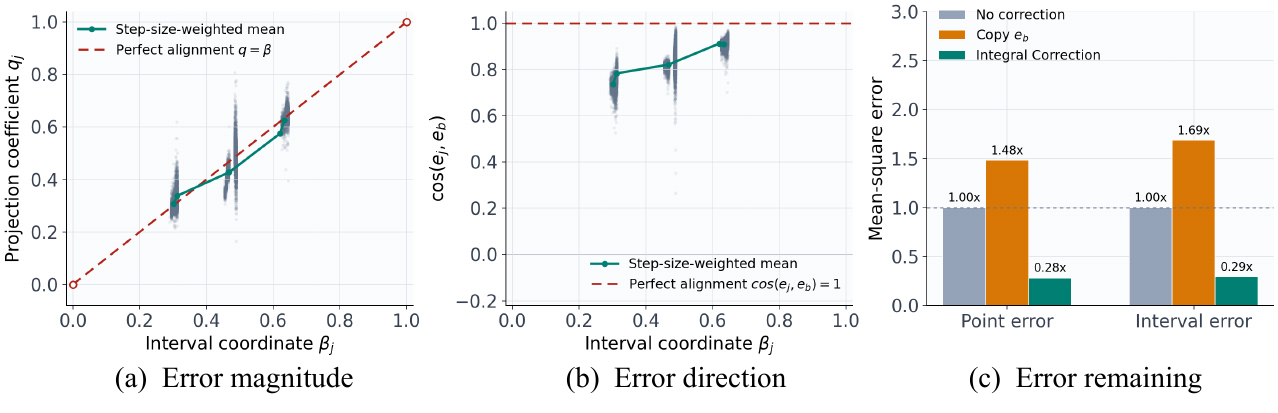}
    \caption{Endpoint-error diagnostics on HunyuanVideo, aggregated over the full VBench prompt set. Panels show projection coefficients $q_j$ against $\beta_j$, cosine similarities between $e_j$ and $e_b$, and normalized pointwise and interval-accumulation errors.}
    \label{fig:hunyuan_error}
\end{figure*}

We examine the endpoint-error approximation on HunyuanVideo over the full VBench prompt set. Figure~\ref{fig:hunyuan_error} shows that the projection coefficients approximately follow $q_j=\beta_j$, while the mean cosine similarity is approximately $0.75$--$0.90$. These measurements address two distinct requirements of the endpoint approximation: the projection coefficients characterize the growth of the error component along $e_b$, and cosine similarity measures how well this direction represents the interior error. 
Their agreement supports using a time-scaled endpoint residual to estimate errors in video generation.

Since $0<\beta_j<1$ at interior steps, directly copying $e_b$ assigns excessive magnitude to the error component along the endpoint direction, particularly near the interval start. Scaling by $\beta_j$ accounts for its observed growth, explaining the lower pointwise and interval-accumulation errors in the figure.

\label{app:video_diagnostics}

\subsection{Endpoint-Error Diagnostics with RAIC Enabled and Disabled}
\label{app:raic_on_off}

With SGVE enabled, we compare projection coefficients and cosine similarities with RAIC enabled and disabled on FLUX.1-dev and HunyuanVideo. This comparison examines whether the endpoint-error relationship remains informative along trajectories modified by correction.

\begin{figure*}[t]
    \centering
    \includegraphics[width=\textwidth]{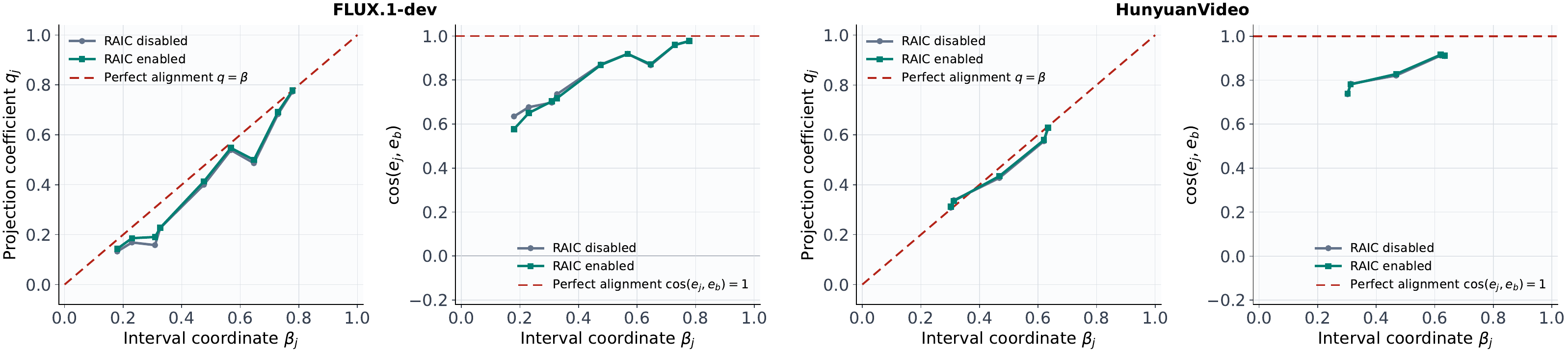}
    \caption{Projection coefficients and cosine similarities with RAIC enabled and disabled on FLUX.1-dev and HunyuanVideo.}
    \label{fig:raic_on_off}
\end{figure*}

As shown in Fig.~\ref{fig:raic_on_off}, HunyuanVideo's projection curves largely overlap and remain close to the linear reference. Local fluctuations on FLUX.1-dev occur in both settings. Together, the similar magnitude and alignment trends indicate that RAIC changes the sampling states while preserving the local error structure used by the endpoint approximation.

\begin{figure*}[t]
    \centering
    \includegraphics[width=\textwidth]{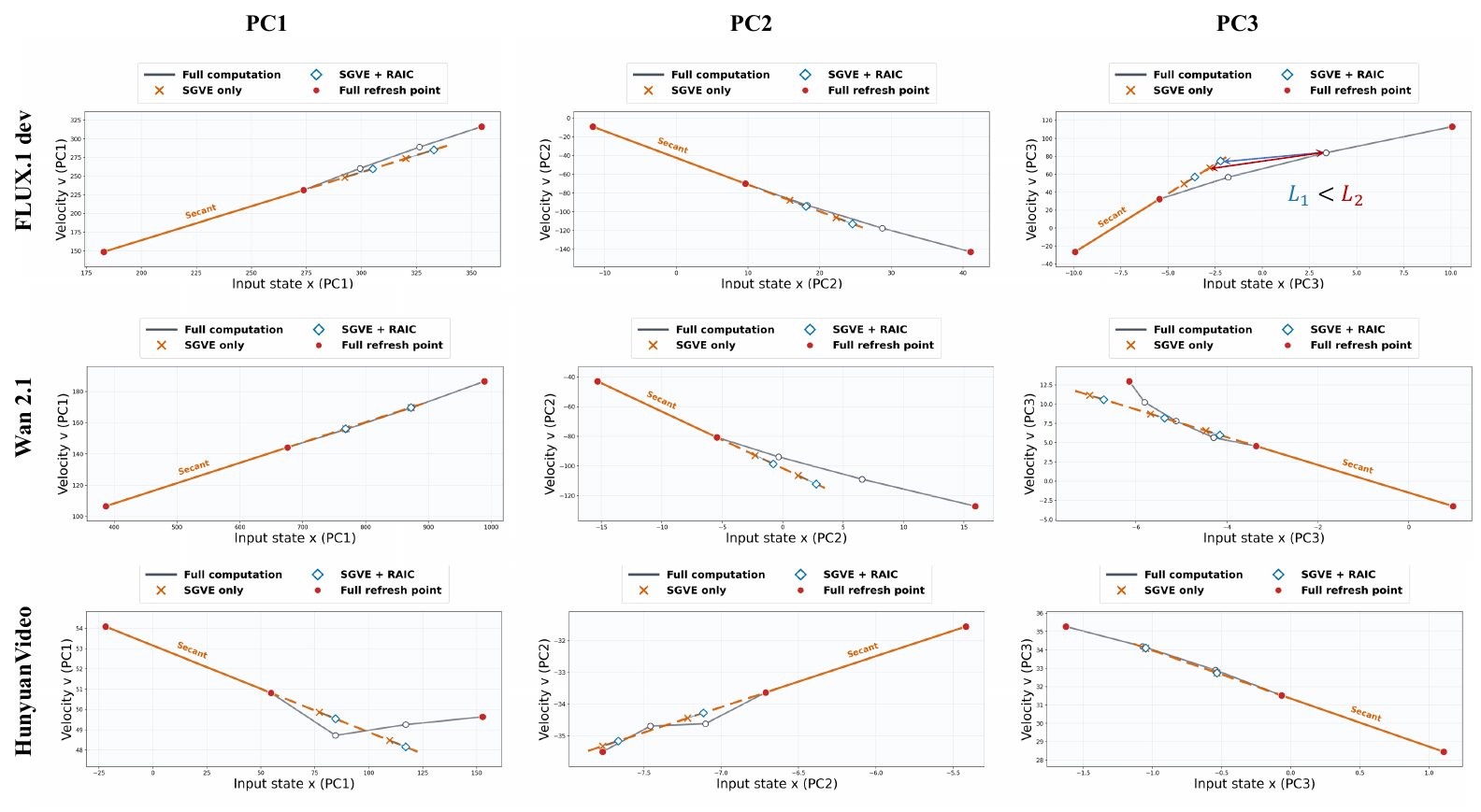}
    \caption{PCA-projected state--velocity comparisons under a shared fixed refresh schedule. Rows correspond to FLUX.1-dev, Wan 2.1, and HunyuanVideo; columns show the first three principal components.}
    \label{fig:raic_compare}
\end{figure*}
\subsection{Trajectory Comparison under a Fixed Refresh Schedule}
\label{app:fixed_schedule}

We compare full computation, SGVE only, and SGVE + RAIC using identical initial noise, conditioning, and sampling-time grids, with a shared fixed refresh schedule for the two accelerated variants. States and velocities are projected separately using shared PCA coordinates across variants.

As shown in Fig.~\ref{fig:raic_compare}, SGVE alone can follow the local state--velocity trend while accumulating deviations from the full-computation reference. Adding RAIC brings the local evolution closer to the reference by correcting the state from which subsequent extrapolation proceeds.

\section{Additional Visualizations}
\label{app:more_vis}

\begin{figure}[!htbp]
    \centering

    \includegraphics[width=\linewidth]{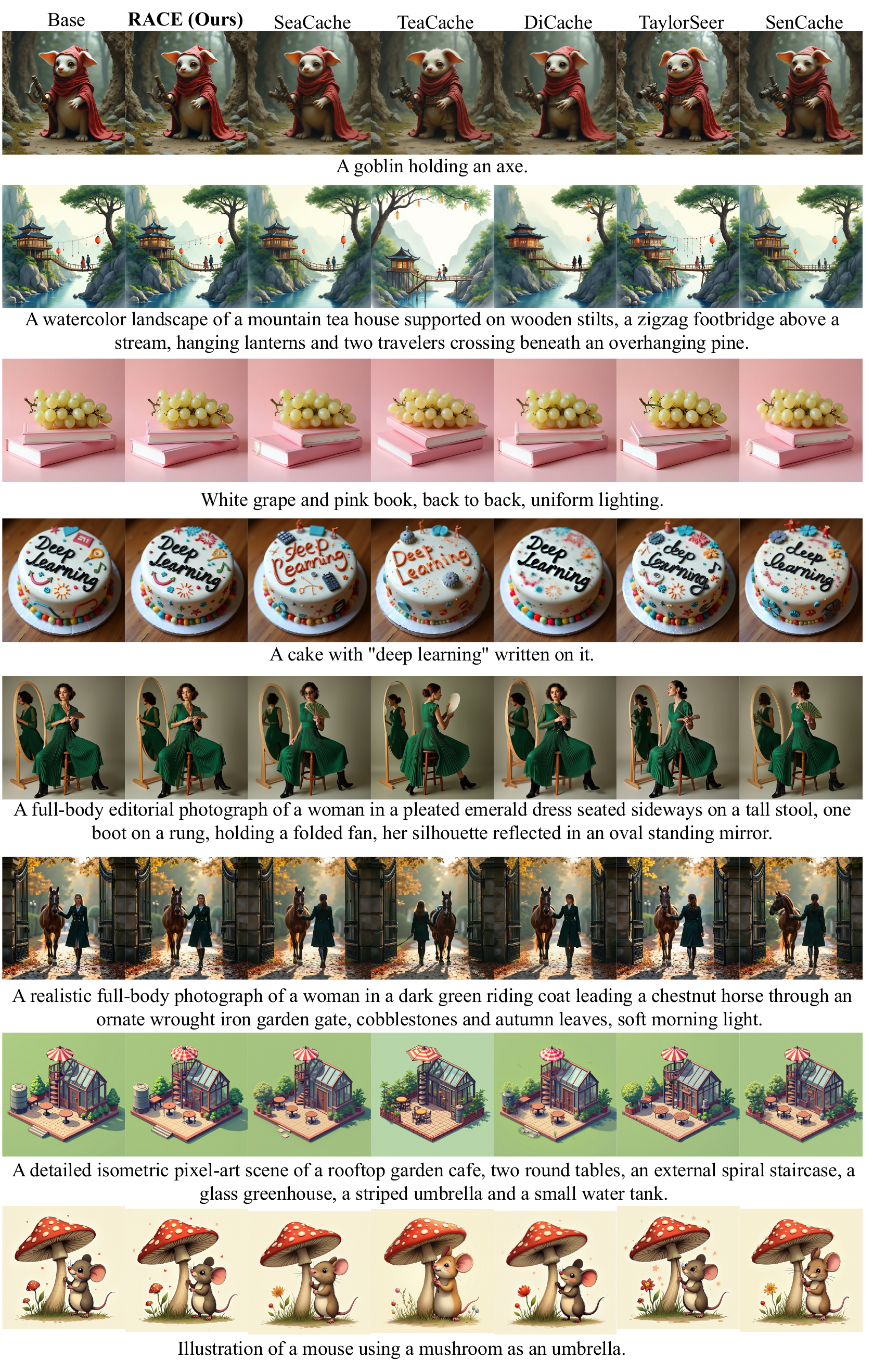}

    \caption{More qualitative comparison results on Flux.1-dev at refresh ratios of approximately 30\%.}
    \label{fig:flux-additional-low}
\end{figure}

\begin{figure}[!htbp]
    \centering

    \includegraphics[width=\linewidth]{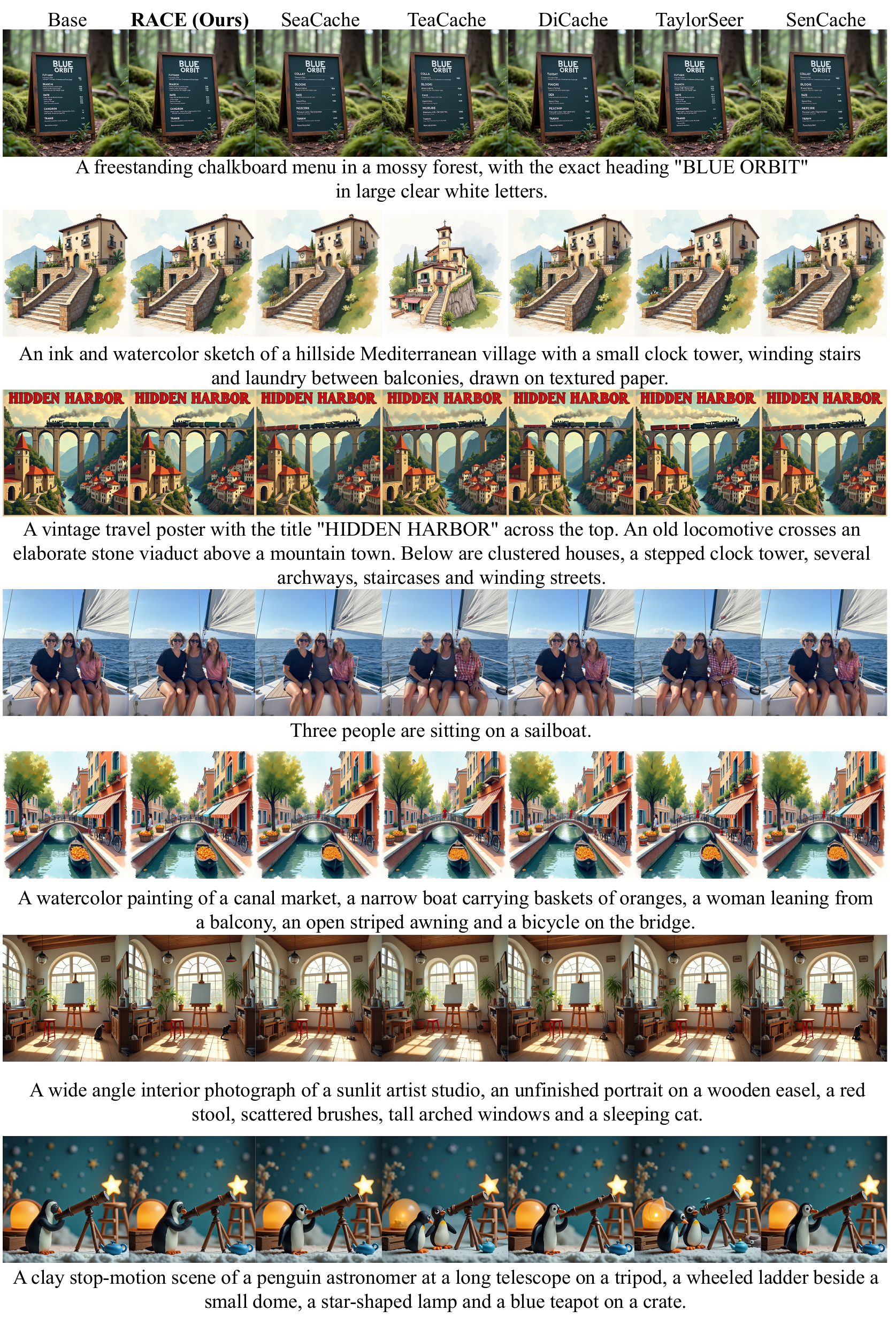}

    \caption{More qualitative comparison results on Flux.1-dev at refresh ratios of approximately 50\%.}
    \label{fig:flux-additional-high}
\end{figure}

\begin{figure}[!htbp]
    \centering

    \includegraphics[width=\linewidth]{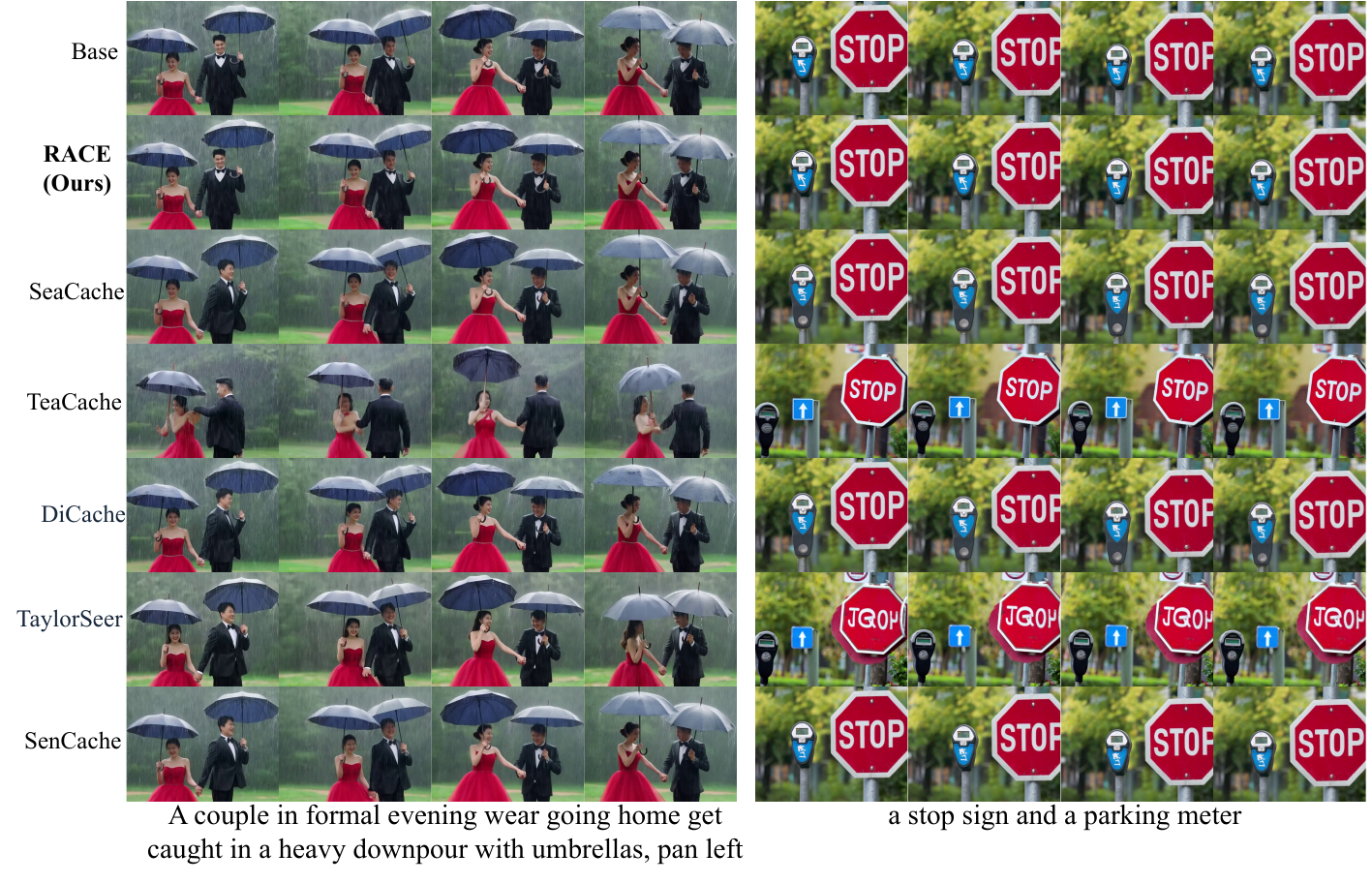}

    \caption{More qualitative comparison results on HunyuanVideo at refresh ratios of approximately 50\% (left) and 30\% (right).}
    \label{fig:hunyuan-additional}
\end{figure}

\begin{figure}[!htbp]
    \centering

    \includegraphics[width=\linewidth]{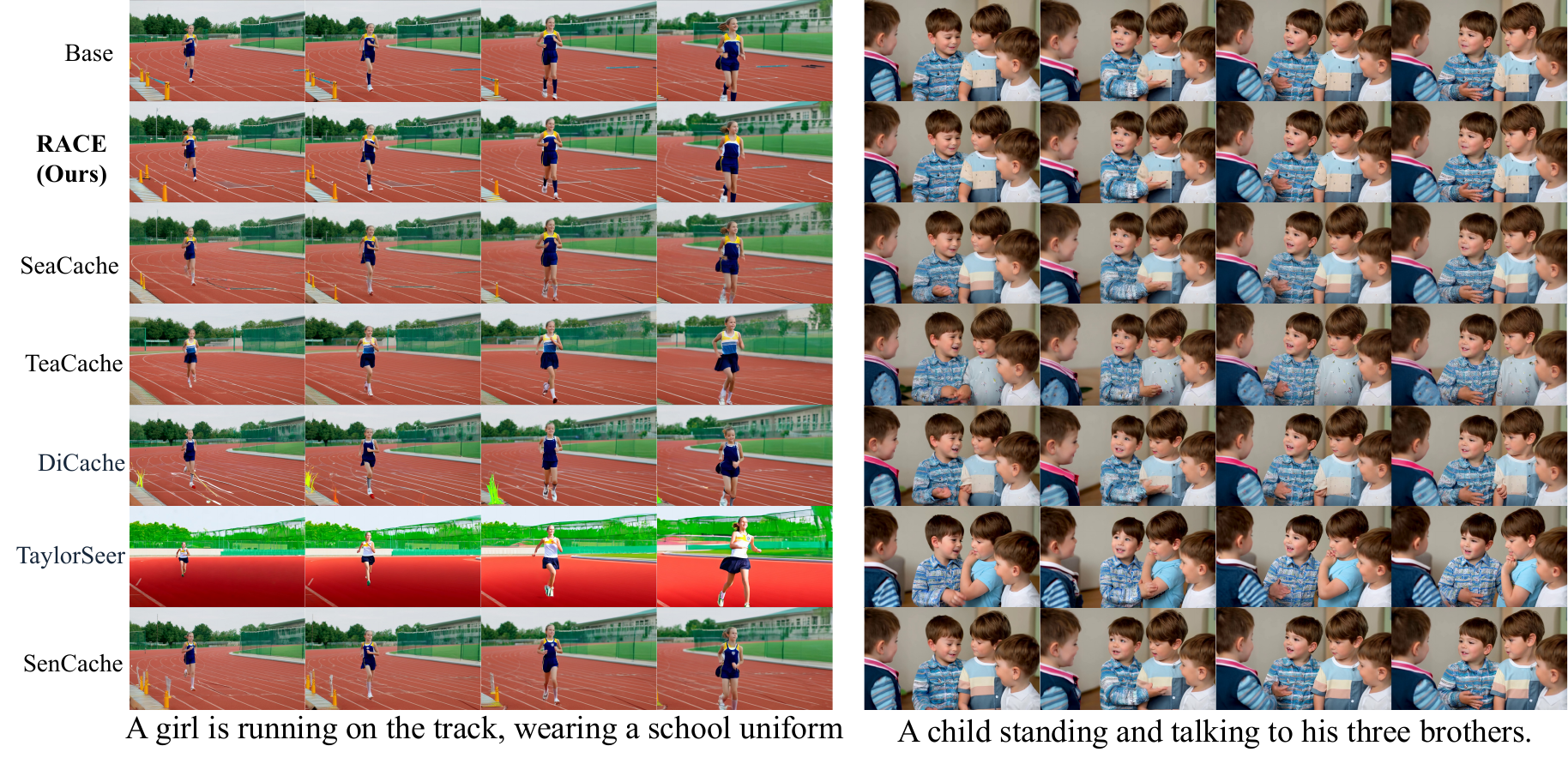}

    \caption{More qualitative comparison results on Wan 2.1 1.3B at refresh ratios of approximately 50\% (left) and 30\% (right).}
    \label{fig:wan-additional}
\end{figure}

\begin{figure}[!htbp]
    \centering

    \includegraphics[width=\linewidth]{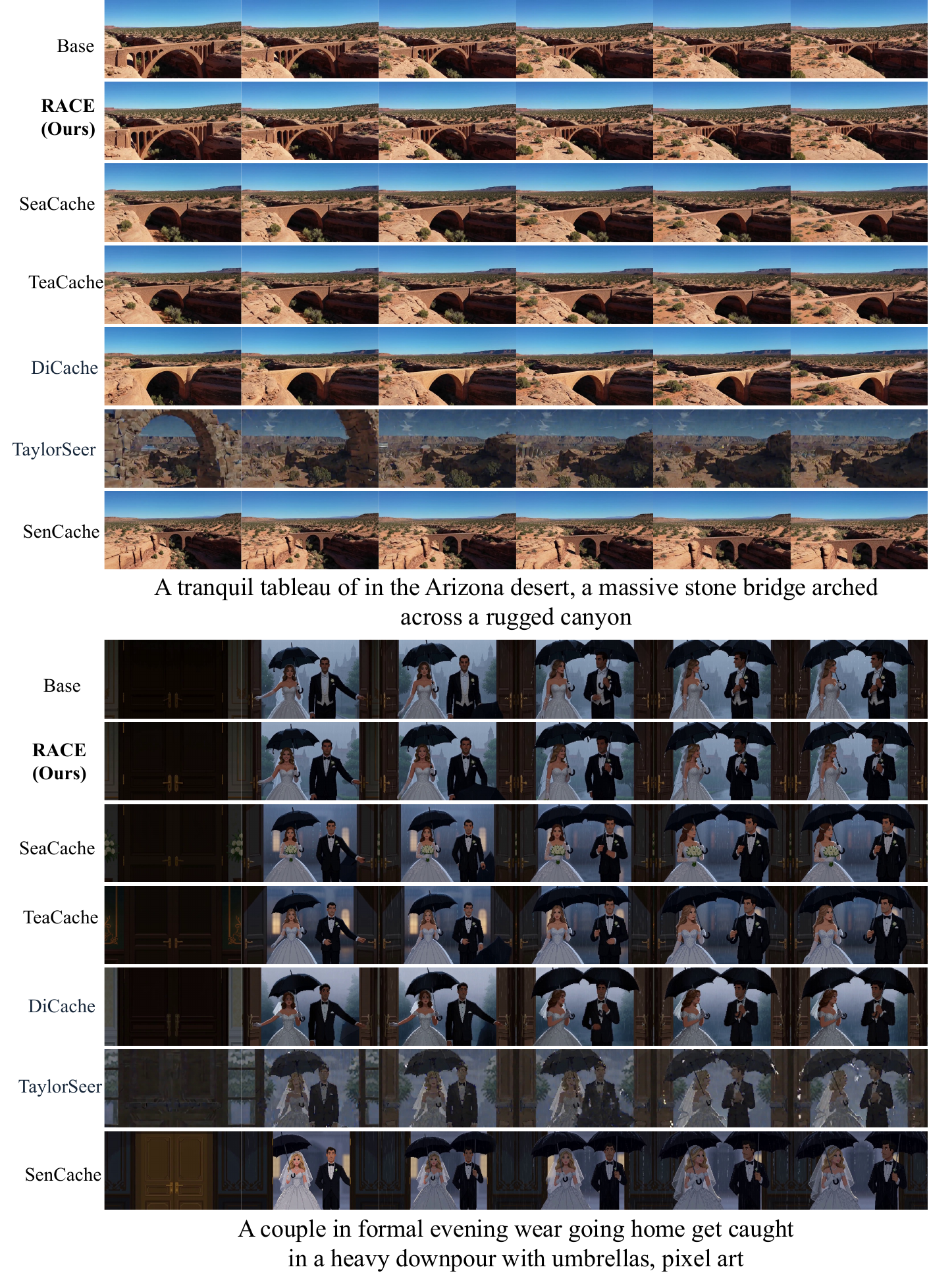}

    \caption{More qualitative comparison results on MiniMax-H3 at refresh ratios of approximately 30\% .}
    \label{fig:h3-additional}
\end{figure}

Figures~\ref{fig:flux-additional-low} and Figures~\ref{fig:flux-additional-high} provide additional qualitative comparisons on FLUX.1-dev  at refresh ratios of approximately 30\% and 50\%.
Figures~\ref{fig:wan-additional} and Figures~\ref{fig:hunyuan-additional} provide additional qualitative comparisons on Wan2.1 1.3B and HunyuanVideoat refresh ratios of approximately 30\% and 50\%.
Figures~\ref{fig:h3-additional} provide additional qualitative comparisons on MiniMax-H3 at refresh ratios of approximately 30\%.
These examples complement the main-text results, comparing RACE and other caching methods with the full-computation reference across different prompts.

\end{document}